\documentclass[10pt,twocolumn,letterpaper]{article}

\usepackage{cvpr}              % To produce the CAMERA-READY version
\usepackage{colortbl}
\usepackage{graphicx}
\usepackage{soul}
\usepackage{enumitem}
\usepackage{bm}
\usepackage{lipsum}
\usepackage{multirow}
\usepackage{amsmath}
\usepackage{bbm}
\usepackage{booktabs}
\usepackage{adjustbox}
\usepackage{tabularx}
\definecolor{ourscolor}{RGB}{245,242,252}

\definecolor{cvprblue}{rgb}{0.21,0.49,0.74}
\usepackage[pagebackref,breaklinks,colorlinks,allcolors=cvprblue]{hyperref}

\def\confName{CVPR}
\def\confYear{2027}

\title{GMWorld: Geometry-Aware Multimodal Generation for Autonomous Driving}

\author{
Jinlong Wang$^{1}$,
Yuang Jia$^{1}$,
Junhong Lin$^{1}$,
Linhui Wang$^{1}$,
Siyuan Lu$^{2}$,\\
Yaoyi Li$^{2}$,
Lin Cheng$^{2}$ and
Wei Gao$^{1}$%
\thanks{Corresponding author, {\tt\small gaowei262@pku.edu.cn}}%
\\[4pt]
$^{1}$~School of Electronic and Computer Engineering, Shenzhen Graduate School,\\
Peking University, Shenzhen, China\\
$^{2}$~Yinwang Intelligent Technology Co. Ltd.\\
}

\begin{document}
\maketitle
\begin{abstract}
Joint camera and LiDAR generation supports data augmentation and simulation-based testing for autonomous driving. Existing cascaded methods rely on intermediate outputs. Although single-stage generation avoids this, cross-modal correspondence remains ambiguous due to differences in sensor projection and sampling. Moreover, existing single-modal fidelity metrics do not capture cross-modal geometric consistency. To this end, we propose GMWorld, a geometry-aware framework for multimodal generation. To establish cross-modal geometric correspondence, we introduce a Ray Geometry Prior (RGP) to construct geometric candidates and employ Bidirectional Geometric Interaction (BGI) to select and transfer complementary information. Reliability-aware Geometric Refinement (RGR) further adjusts candidate weights and modulates message strength during training. Besides, we introduce X-Metric, an evaluation suite that quantifies cross-modal geometric consistency in terms of regional distributions, boundary alignment, local range ordering, and pointwise range consistency. 
On nuScenes, GMWorld achieves an FID/FVD of 2.72/8.83 for video generation, an MMD/JSD of $0.13 \times 10^{-4}$/0.027 for point-cloud generation, and an aggregate cross-modal consistency score (XMC) of 75.83. The generated data also improve downstream perception, highlighting GMWorld's potential for data generation in driving simulators.
\end{abstract}

\section{Introduction}
\label{sec:introduction}
Joint generation of camera videos and LiDAR sequences can augment training data~\cite{13-Data-driven-review,14-3d-4d-survey} for autonomous driving perception~\cite{31-c2e,32-cods,33-l4dr,34-v2xr} and support simulation-based testing~\cite{12-unisim}. The central objective is to maintain the generation quality of each modality while ensuring consistent scene representations across modalities~\cite{2-omnigen,1-x-drive,3-genesis}. 

\begin{figure}[!t]
    \centering
    \includegraphics[width=\columnwidth]{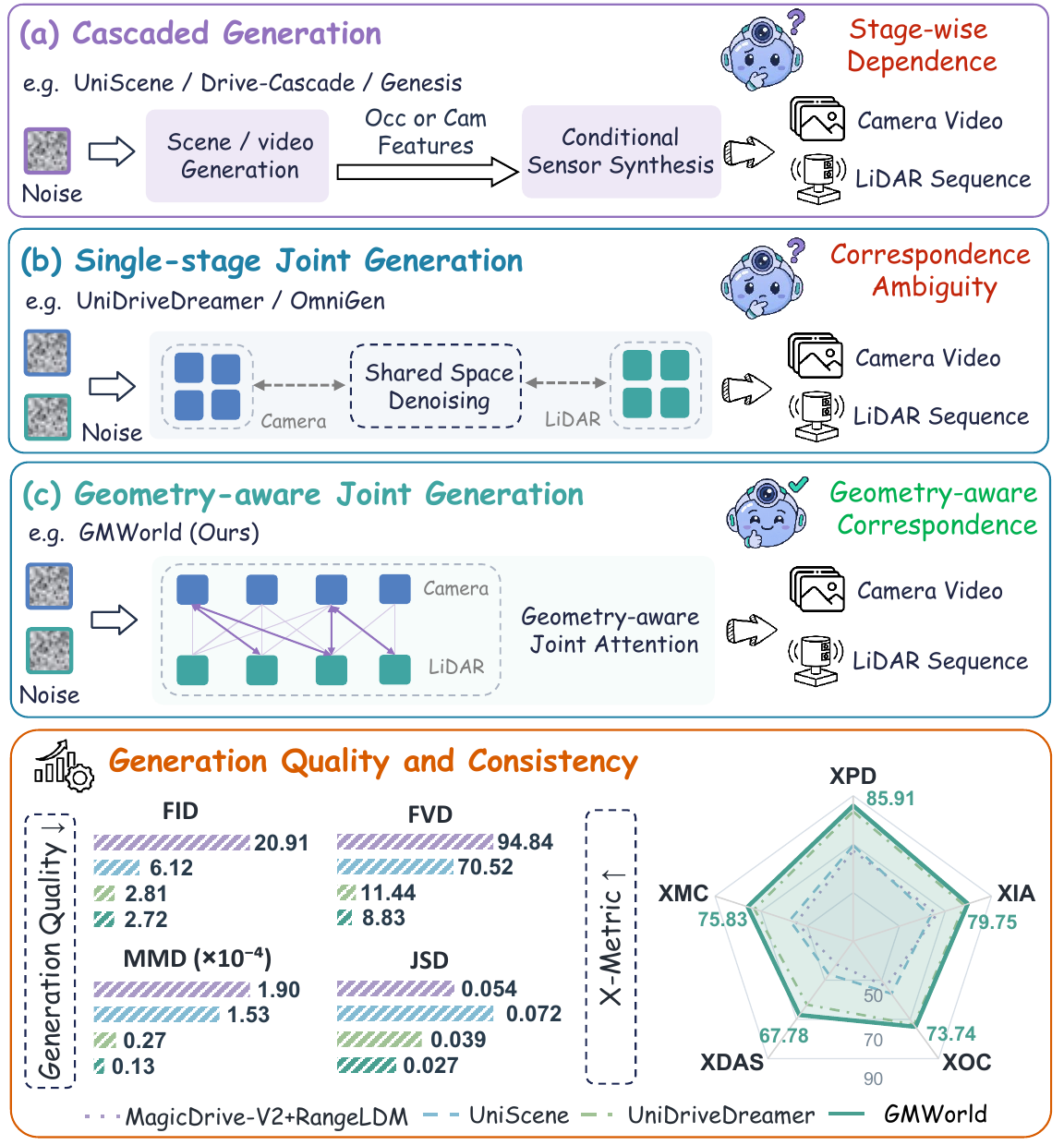}
    \caption{\textbf{The motivation of our GMWorld.} Top: Comparison of cascaded, single-stage joint, and our geometry-aware joint generation paradigms. Bottom: Generation quality ($\downarrow$) and cross-modal consistency ($\uparrow$) experimental results.}
    \label{fig:teaser}
\end{figure}

% Existing multimodal generation methods mainly follow cascaded or single-stage generation paradigms. Genesis~\cite{3-genesis}, Drive-Cascade~\cite{7-drive-Cascade}, and UniScene~\cite{6-uniscene} use intermediate scene representations or staged synthesis. Single-stage methods jointly model both modalities within the same generation process: UniDriveDreamer~\cite{4-unidrivedreamer} jointly processes camera and LiDAR token sequences with a shared diffusion Transformer (DiT), while OmniGen~\cite{2-omnigen} uses a shared bird's-eye-view (BEV) representation.

Existing cascaded generation methods, including Genesis~\cite{3-genesis}, Drive-Cascade~\cite{7-drive-Cascade}, and UniScene~\cite{6-uniscene}, rely on intermediate representations or staged synthesis, limiting bidirectional information exchange. To overcome this stage-wise dependence, single-stage methods jointly model both modalities: UniDriveDreamer~\cite{4-unidrivedreamer} processes camera and LiDAR tokens with a shared diffusion Transformer (DiT), while OmniGen~\cite{2-omnigen} uses a shared bird's-eye-view (BEV) representation.

However, single-stage joint generation still faces correspondence ambiguity, as differences in camera and LiDAR projection and sampling make it difficult to match local features corresponding to the same physical surface. Furthermore, we observe that existing single-modal fidelity metrics~\cite{10-jsd,11-mmd,9-fvd} do not capture cross-modal consistency. Although existing depth-alignment metrics~\cite{1-x-drive} assess geometric consistency, mean absolute disparity error alone provides limited insight into structural mismatches in layout, boundaries, and local depth ordering.

For the first limitation, a natural approach is to exploit sensor calibration to guide information exchange between potentially corresponding regions of the two modalities~\cite{1-x-drive,5-holodrive}.
% X-Drive and HoloDrive have explored this direction.
Nevertheless, calibration only constrains the candidate regions and cannot determine the actual scene surfaces. Consequently, spatial transformations or candidate construction alone cannot determine which information benefits the current generation state.
Moreover, geometric candidates may not contain useful information, and both the reliability of candidate features and the information requirements of the two modalities vary across generation stages. This calls for the adaptive selection of reliable and complementary information.

To this end, we propose \textbf{GMWorld}, a geometry-aware framework for joint camera and LiDAR generation within a single-stage DiT. To mitigate correspondence ambiguity caused by unknown depth, we introduce Ray Geometry Prior (RGP), which combines shared ray encoding with multi-range projection to construct sparse cross-modal candidates. Building on this prior, Bidirectional Geometric Interaction (BGI) combines feature similarity with geometric biases to selectively exchange complementary information between modalities. Finally,  to reduce interference from unreliable geometric information, Reliability-aware Geometric Refinement (RGR) uses predicted range distributions and reliability feedback to refine candidate weights and regulate message strength during training.

For the second limitation, we introduce \textbf{X-Metric}, a comprehensive evaluation suite for cross-modal geometric consistency. It compares image-reconstructed surfaces with generated point clouds along shared LiDAR rays, assessing regional distributions, boundary alignment, local range ordering, and pointwise range consistency from coarse to fine. This complements single-modal fidelity metrics.

On nuScenes, GMWorld achieves an FID/FVD of 2.72/8.83 for video generation, an MMD/JSD of $0.13 \times 10^{-4}$/0.027 for point-cloud generation, and an aggregate cross-modal consistency score (XMC) of 75.83. We further demonstrate that the generated data improve 3D detection performance. These results show that GMWorld produces high-quality outputs in both modalities while maintaining geometric consistency, supporting multimodal data construction. Our contributions are summarized as follows:

\begin{itemize}
    \item We propose \textbf{GMWorld}, a geometry-aware framework for multimodal generation. To establish cross-modal geometric correspondence, we construct geometric candidates using RGP, select and transfer complementary information through BGI. RGR further adjusts candidate weights and modulates message strength.
    \item We introduce \textbf{X-Metric}, quantifying cross-modal geometric consistency from coarse to fine in terms of regional distributions, boundary alignment, local range ordering, and pointwise range consistency.
    \item Extensive experiments on nuScenes demonstrate that GMWorld achieves high generation quality and cross-modal geometric consistency while improving downstream perception performance.
\end{itemize} 
\section{Related Work}

\textbf{Multimodal Driving Scene Generation.}
Existing methods follow cascaded or single-stage paradigms. Cascaded methods generate both modalities from semantic occupancy (UniScene~\cite{6-uniscene}, Drive-Cascade~\cite{7-drive-Cascade}) or condition LiDAR generation on generated videos (Genesis~\cite{3-genesis}, HelloWorld~\cite{26-helloworld}). Single-stage methods jointly model both modalities through shared BEV representations (OmniGen~\cite{2-omnigen}) or a shared DiT (UniDriveDreamer~\cite{4-unidrivedreamer}). 
However, cascaded generation relies on intermediate outputs. Single-stage joint generation avoids this dependence but still faces cross-modal correspondence ambiguity. To address this ambiguity, X-Drive~\cite{1-x-drive} combines epipolar sampling with bidirectional attention to learn local correspondences. Yet without surface depth, geometric constraints alone cannot uniquely determine which candidates correspond to the same physical surface.

\textbf{Cross-Modal Consistency Metrics.}
Single-modal fidelity metrics, including FID~\cite{8-fid}, FVD~\cite{9-fvd}, MMD~\cite{11-mmd}, and JSD~\cite{10-jsd}, do not capture cross-modal consistency.
Favorable scores can therefore coexist with spatial misalignment between paired images and point clouds.
% OmniGen~\cite{2-omnigen} uses downstream multimodal task performance as an indirect consistency proxy.
Depth Alignment Score (DAS)~\cite{1-x-drive} measures mean absolute disparity error but does not explicitly distinguish structural mismatches. We introduce X-Metric to evaluate cross-modal geometric consistency in regional distributions, boundary alignment, local range ordering, and pointwise range consistency.
\section{Method}
\label{sec:method}

\begin{figure*}[!t]
    \centering
    \includegraphics[width=\textwidth]{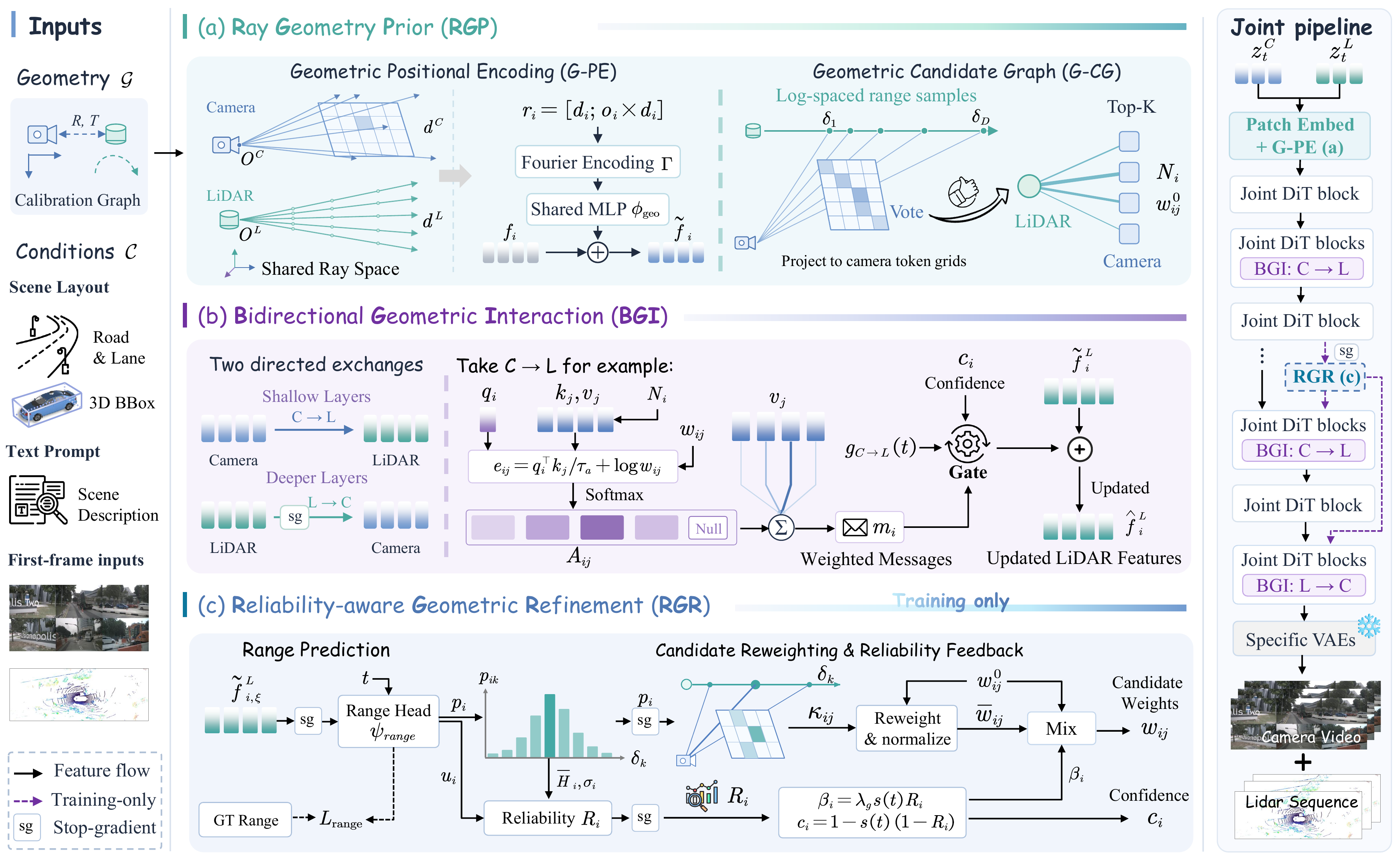}
    \caption{
    \textbf{Overview of GMWorld.}
    % GMWorld jointly generates multi-view camera videos and synchronized LiDAR sequences using a geometry-aware DiT with modality-specific VAEs.
    GMWorld jointly generates camera videos and LiDAR sequences with a geometry-aware DiT and modality-specific VAEs. (a) \textbf{RGP} first encodes shared ray geometry and builds sparse candidates via multi-range projection. Building on this prior, (b) \textbf{BGI} incorporates feature similarity to exchange complementary information bidirectionally. Finally, (c) \textbf{RGR} uses LiDAR-derived range distributions and reliability to refine candidate weights and guide interactions during training.
        % At inference, RGR is disabled and BGI uses the initial geometric priors.
    }
    \label{fig:framework}
\end{figure*}

\subsection{Problem Formulation and Overview}
\label{sec:overview}

Given generation conditions $C$ and geometric conditions $G$, multimodal driving scene generation aims to jointly synthesize multi-view camera videos $X^C$ and LiDAR sequences $X^L$ of the same scene, while maintaining generation quality and cross-modal spatial consistency.
Here, $C$ includes first-frame observations, scene layouts, and text prompts, while $G$ comprises sensor intrinsics, extrinsics, and poses at the corresponding timestamps.
The model learns the conditional joint distribution $p_\theta(X^C,X^L\mid C,G)$, where $\theta$ denotes its learnable parameters.

As illustrated in Fig.~\ref{fig:framework}, we propose \textbf{GMWorld}, a geometry-aware framework  using a single-stage joint DiT with a shared flow-matching time $t\in[0,1]$. Ray Geometry Prior (RGP) first encodes spatial relationships and constructs sparse cross-modal candidates. Building on this prior, Bidirectional Geometric Interaction (BGI) provides additional feature exchange. During training, Reliability-aware Geometric Refinement (RGR) predicts range distributions from intermediate LiDAR features and adjusts candidate weights and message strengths in subsequent BGI layers. Notably, the joint DiT backbone retains joint self-attention over camera and LiDAR tokens.

% 是message strengths 还是confidence?

\subsection{Ray Geometry Prior}
\label{sec:rgp}

Differences in camera and LiDAR projection and sampling hinder 2D positional encodings from capturing cross-modal 3D relationships.
Moreover, unknown surface ranges mean that calibration only constrains the correspondence search region. Therefore, we introduce \textbf{R}ay \textbf{G}eometry \textbf{P}rior (\textbf{RGP}), which encodes observation rays in a common coordinate system and constructs cross-modal candidates through multi-range projection, as shown in Fig.~\ref{fig:framework}(a).

\textbf{Geometric Positional Encoding (G-PE).}
Patch embedding converts noisy latents into token features $f_i^m$, where $m\in\{C,L\}$ denotes the camera or LiDAR modality and $i$ indexes tokens. To encode observation positions and directions, we transform each token's observation ray into the LiDAR coordinate system at the corresponding timestamp. Its origin $o_i^m$ and unit direction $d_i^m$ define a 6-D Pl\"ucker representation $r_i^m$, which is encoded into the feature:
\begin{equation}
\begin{aligned}
r_i^m
&=[d_i^m;\,o_i^m\times d_i^m],
\\
\widetilde f_i^m
&=f_i^m+\phi_{geo}\!\left(\Gamma(r_i^m)\right),
\end{aligned}
\label{eq:ray_encoding}
\end{equation}
where $[\cdot;\cdot]$ and $\times$ denote concatenation and the cross product.
$\Gamma$ is Fourier encoding, and $\phi_{geo}$ is a shared MLP mapping the encoding to the token feature dimension. The resulting features $\widetilde f_i^m$ are passed to the joint backbone.
Camera rays are obtained by back-projecting token centers, while LiDAR ray directions are aggregated from the scan directions within each token and normalized.

\textbf{Geometric Candidate Graph (G-CG).}
To capture potential correspondences at different ranges, we sample points along the rays of the scan cells covered by each LiDAR token and project them into the camera views, independently for each latent frame. Logarithmically spaced ranges provide broad coverage while preserving finer sampling at close distances. For LiDAR token $i$, let $n_{ij}$ denote the number of valid projections falling within camera token $j$. To limit interaction cost, we retain up to $K$ candidates with the highest counts to form $N_i$ and normalize their counts into initial geometric weights:
\begin{equation}
\begin{aligned}
N_i
&=\operatorname{TopK}_{j:n_{ij}>0}(n_{ij}),
\\
w_{ij}^0
&=\frac{n_{ij}}{\sum_{j'\in N_i}n_{ij'}},
\end{aligned}
\label{eq:geometric_candidates}
\end{equation}
where $N_i$ contains the selected candidate indices, $K$ is the candidate limit, and $j'$ indexes $N_i$. Projections behind the camera or outside the image are excluded.
\textit{LiDAR-to-camera} reuses the retained connections, reselecting candidates and renormalizing forward weights at the camera side. % TODO：啥意思啊这句话

\subsection{Bidirectional Geometric Interaction}
\label{sec:bgi}

Geometric priors constrain the candidate set, but candidate relevance and the complementary information needed by each modality evolve during generation. Thus, we design the \textbf{B}idirectional \textbf{G}eometric \textbf{I}nteraction (\textbf{BGI}) as an additional residual path alongside backbone joint self-attention. As shown in Fig.~\ref{fig:framework}(b), based on geometric priors, BGI selects candidate information, aggregates cross-modal messages, and modulates their strength through directional time schedules to update the receiving features.
% At selected blocks, this additional residual path follows joint self-attention and precedes text cross-attention. % TODO： 这句话感觉要不就是在附录再介绍，毕竟前文根本没有讲DiT内部的具体结构
 
% \textbf{Cross-Modal Feature Selection.}
% To identify relevant features among geometric candidates, we incorporate geometric weights as biases in cross-modal attention.
Taking the \textit{camera-to-LiDAR} interaction as an example, BGI takes LiDAR features $\widetilde f_i^L$ and camera candidates $\widetilde f_j^C$ as inputs and produces updated LiDAR features $\widehat f_i^L$. To determine each camera candidate's contribution, separate layer normalization and independent linear projections produce LiDAR queries $q_i$, camera keys $k_j$, and values $v_j$. Queries and keys are further $\ell_2$-normalized to reduce the influence of feature magnitude. The candidate matching score is
\begin{equation}
e_{ij}
=
\frac{q_i^\top k_j}{\tau_a}
+\log w_{ij},
\qquad j\in N_i,
\label{eq:geometry_attention}
\end{equation}
where $N_i$ is the camera candidate set constructed by RGP, $\tau_a>0$ is the attention temperature, and $w_{ij}$ is the current geometric weight, initially $w_{ij}^0$.
The normalized inner product measures feature similarity, while the geometric bias incorporates projection-based support.

To avoid forced transfer when no suitable match exists, BGI introduces a null candidate with a zero value vector. Its score $e_{i\varnothing}$ is predicted from $q_i$ through a learnable linear mapping. Normalization over real and null candidates yields attention weights $A_{ij}$, which aggregate camera values into a message $m_i$ for LiDAR:
\begin{equation}
\begin{aligned}
A_{ij}
&=
\frac{\exp(e_{ij})}
{\exp(e_{i\varnothing})+
\sum_{j'\in N_i}\exp(e_{ij'})},
\\
m_i
&=
W_p\sum_{j\in N_i}A_{ij}v_j,
\end{aligned}
\label{eq:cross_modal_message}
\end{equation}
where $j'$ indexes candidates, and $W_p$ maps the aggregated message to the LiDAR feature dimension. The null candidate allows attention to real candidates to be reduced; $m_i$ is zero when no valid candidate exists. \textit{LiDAR-to-camera} follows the same mechanism, using camera features as queries and LiDAR candidates as keys and values. Parameters are independent across directions and interaction layers.

% \textbf{Bidirectional Interaction Modulation.}
While aggregation determines what information to transfer, message strength should reflect the modalities' evolving complementary roles. Camera features provide appearance and semantic cues, whereas emerging LiDAR structure supplies spatial constraints for camera generation.
We therefore place \textit{camera-to-LiDAR} BGI in shallower layers and \textit{LiDAR-to-camera} BGI in deeper layers. 
Beyond this layer-wise arrangement, we use cosine schedules to weaken the \textit{camera-to-LiDAR} messages and strengthen the \textit{LiDAR-to-camera} as flow-matching time $t$ advances from 0 to 1:
\begin{equation}
\begin{aligned}
g_{C\rightarrow L}(t)
&=
\frac{1+\cos\!\left(\pi\eta(t;a_C,b_C)\right)}{2},
\\
g_{L\rightarrow C}(t)
&=
\frac{1-\cos\!\left(\pi\eta(t;a_L,b_L)\right)}{2},
\end{aligned}
\label{eq:directional_schedule}
\end{equation}
where $\eta(t;a,b)=[(t-a)/(b-a)]_0^1$ is normalized progress within $[a,b]$, with $a<b$, and $[\cdot]_0^1$ clips to $[0,1]$. The intervals $[a_C,b_C]$ and $[a_L,b_L]$ are configured independently.

For \textit{camera-to-LiDAR} interaction, we modulate the message $m_i$ using the temporal schedule $g_{C\rightarrow L}(t)$ and a learnable gate, while bounding the update magnitude to avoid excessive perturbation of the receiving features. The resulting residual $\Delta f_i^L$ updates the features as:
\begin{equation}
\widehat f_i^L
=
\widetilde f_i^L+\Delta f_i^L.
\end{equation}

\textit{LiDAR-to-camera} follows the same scheme, modulated by $g_{L\rightarrow C}(t)$, to obtain camera features $\widehat f_j^C$. To reduce interference from the camera generation objective with LiDAR geometry learning through this interaction path, we stop gradients through the source LiDAR features while retaining their forward guidance for camera generation. 
% The updated features continue through the backbone, whose existing cross-modal joint self-attention remains unchanged. % TODO

\subsection{Reliability-aware Geometric Refinement}
\label{sec:rgr}

% Intermediate LiDAR features provide scene-specific range cues that can further guide BGI candidate matching, but their accuracy varies with noise levels and local structure. We therefore introduce \textbf{R}eliability-aware \textbf{G}eometric \textbf{R}efinement (\textbf{RGR}), which uses predicted range distributions and reliability to adjust candidate weights and message strengths in subsequent BGI layers during training, as shown in Fig.~\ref{fig:framework}(c).

Intermediate LiDAR features provide range cues for BGI, but their accuracy varies with noise levels and local structure. We therefore introduce \textbf{R}eliability-aware \textbf{G}eometric \textbf{R}efinement (\textbf{RGR}) to adjust candidate weights and message strengths using predicted range distributions and reliability, as shown in Fig.~\ref{fig:framework}(c). To guide backbone learning without additional range prediction at inference, we apply this feedback only during training.

For \textit{camera-to-LiDAR} interaction, LiDAR token $i$ is the query and camera tokens $j\in N_i$ are candidates. A prediction head takes intermediate LiDAR features
$\widetilde f_{i,\xi}^L$ and flow-matching time $t$ as input,
producing a range distribution $p_i$ and a validity score
$u_i\in[0,1]$, where $\xi$ denotes the backbone layer
from which the head reads features. The distribution uses $D$ logarithmically spaced range centers $\{\delta_k\}_{k=1}^D$, with $p_{ik}$ denoting the probability of bin $k$. Combining normalized entropy $\overline H_i=-\sum_{k=1}^D p_{ik}\log p_{ik}/\log D$ with the spread in metric range $\sigma_i$ gives
\begin{equation}
R_i
=
u_i
\left[1-\frac{\overline H_i}{H_0}\right]_0^1
\left[1-\frac{\sigma_i}{\sigma_0}\right]_0^1,
\label{eq:geometry_reliability}
\end{equation}
where $H_0$ and $\sigma_0$ are the corresponding thresholds, and $[\cdot]_0^1$ clips to $[0,1]$. Concentrated distributions with smaller range spread and higher validity receive higher reliability.

To use the full distribution, we project each range center along the LiDAR token's observation ray. A Gaussian kernel measures proximity to each camera candidate center, and probability-weighted aggregation gives geometric support $\kappa_{ij}$.
Combining this support with the initial RGP weights yields: 
\begin{equation}
\bar w_{ij}
=
\frac{w_{ij}^0\kappa_{ij}}
{\sum_{j'\in N_i}w_{ij'}^0\kappa_{ij'}},
\label{eq:candidate_refinement}
\end{equation}
where $j'$ indexes the original camera candidate set $N_i$. This operation preserves existing connections and retains initial weights when no valid projection is available.
% Support computation is detailed in the appendix.

To limit the influence of unstable predictions, reliability controls the local refinement strength:
\begin{equation}
\beta_i
=
\lambda_g s(t)R_i,
\label{eq:refinement_strength}
\end{equation}
where $\lambda_g\in[0,1]$ sets the maximum refinement strength.
The feedback factor $s(t)\in[0,1]$ increases with flow-matching time $t$, progressively strengthening reliable feedback during generation. Subsequent BGI layers use: 
\begin{equation}
\begin{aligned}
w_{ij}
&=
(1-\beta_i)w_{ij}^0+\beta_i\bar w_{ij},
\\
c_i
&=
1-s(t)(1-R_i),
\end{aligned}
\label{eq:reliability_feedback}
\end{equation} % TODO：感觉这一边的超参数太多了
where $w_{ij}$ enters BGI candidate matching and $c_i$ scales the aggregated message to $c_i m_i$ before subsequent gating and feature updates. Reliable predictions strengthen refinement; unreliable predictions retain more of the initial prior and attenuate message transfer. For \textit{LiDAR-to-camera} interaction, refined weights are renormalized over the LiDAR candidates associated with each camera query, whose mean reliability controls weight mixing and message strength.

To keep range prediction grounded in geometric supervision,
we detach the predictions used for feedback, preventing the
generation loss from updating the range head. We also detach the head inputs so that auxiliary range supervision
does not directly alter the backbone features. The refined weights and confidence still guide subsequent BGI layers, allowing the backbone to learn through flow matching under these geometry-guided interactions. At inference, we disable RGR feedback and use the initial geometric weights with $c_i=1$.

\subsection{Training Objective}
\label{sec:objective}

Both modalities share a flow-matching time $t$. For each modality $m\in\{C,L\}$, we interpolate its VAE-encoded latent $z_1^m$ with independently sampled Gaussian noise $\epsilon^m$ to obtain
$z_t^m=t z_1^m+(1-t)\epsilon^m$. Conditioned on both noisy latents, $t$, and $C,G$, the joint backbone predicts the velocity $\hat v_\theta^m$ for each modality. The training objective combines flow matching with auxiliary range supervision:
\begin{equation}
\mathcal L
=
\sum_{m\in\{C,L\}}
\mathbb E\!\left[
\operatorname{MSE}\!\left(
\hat v_\theta^m,z_1^m-\epsilon^m
\right)\right]
+\lambda_r\mathcal L_{range},
\label{eq:training_objective}
\end{equation}
where $\operatorname{MSE}$ denotes mean squared error, the expectation is over training samples, time, and noise,
$z_1^m-\epsilon^m$ is the target velocity, and $\lambda_r$ weights the auxiliary loss. $\mathcal{L}_{range}$ supervises range prediction and validity from intermediate LiDAR features, updating only the RGR prediction head.
% uncertainty, and validity, updating only the RGR prediction head.

\section{Cross-Modal Geometric Consistency}
\label{sec:xmetric}

Single-modal metrics~\cite{8-fid,9-fvd,10-jsd,11-mmd} do not directly assess cross-modal geometry, while DAS~\cite{1-x-drive} measures mean absolute disparity error but does not explicitly distinguish structural mismatch types.
We introduce \textbf{X-Metric} to evaluate four complementary aspects from coarse to fine: regional distributions, boundary alignment, local range ordering, and pointwise range consistency. This design distinguishes boundary and ordering errors hidden by similar regional distributions, as well as range discrepancies that persist despite consistent structural relationships.% 这里感觉得说明一下为什么是这四个层次？
% TODO： regional layout, boundary correspondence, local depth ordering, and absolute distance. 这四个层次的表述感觉还得再优化一下，另外就是引言 相关工作提及的都得一并改一下

% \textbf{Establishing ray correspondences.}
% To compare both modalities along common spatial directions, we intersect image surfaces reconstructed by a fixed metric depth estimator with LiDAR rays in a shared coordinate system. Evaluation is restricted to image-observable geometry within a fixed domain calibrated on real data. Surface absence within the evaluation range contributes to discrepancies, while unobservable image geometry is excluded. 
% and its coverage reported.
%为在相同空间方向上比较两种模态，我们在统一坐标系下计算固定度量深度估计器重建的图像表面与 LiDAR 射线的交点。评价限定于真实数据校准所得固定评价域内的图像可观测几何。评价距离范围内的表面缺失参与差异计算，而不可观测的图像几何不参与评分，并单独报告其覆盖情况。

% Cross-modal Patchwise Distribution \textbf{(XPD)}.
% To assess regional structure, we partition the fixed angular domain at scales $s\in\mathcal S$. At each scale, $\mathcal P_s$ contains regions with observable rays, and $M_a$ is the sum of their evaluation weights within region $a$. The regional discrepancy $d_a^{PD}$ combines the difference in surface-presence proportions with a comparison of weighted log-range quantiles, scaled by the smaller presence proportion.
% We define:

To compare both modalities along common spatial directions, we intersect image surfaces reconstructed by a fixed metric depth estimator with LiDAR rays in a shared coordinate system. Evaluation is restricted to image-observable geometry within a fixed domain calibrated on real data. Surface absence within the evaluation range contributes to discrepancies, while unobservable image geometry is excluded from subsequent consistency measurements.

Cross-modal Patchwise Distribution \textbf{(XPD)}.
To assess regional structure, we partition the fixed angular domain at scales $s\in\mathcal S$. At each scale, $\mathcal P_s$ contains regions with observable rays, and $M_a$ sums the evaluation weights of these rays within region $a$. The regional discrepancy $d_a^{PD}$ combines the difference in surface-presence proportions with a weighted log-range quantile discrepancy, scaled by the smaller presence proportion. The score is defined as:
\begin{equation}
\operatorname{XPD}
=
1-\frac{1}{|\mathcal S|}
\sum_{s\in\mathcal S}
\frac{\sum_{a\in\mathcal P_s}M_a d_a^{PD}}
{\sum_{a\in\mathcal P_s}M_a}.
\label{eq:xmetric_xpd}
\end{equation}

Quantile differences are normalized by a fixed log-range scale and bounded using $\psi(x)=x^2/(1+x^2)$. Comparing distributions within corresponding regions preserves spatial layout while allowing local variation.

Cross-modal Interface Alignment \textbf{(XIA)}.
To detect boundary misalignment concealed by similar regional distributions, XIA measures geometric boundary correspondence while accounting for unmatched boundaries and inconsistent surface presence. We extract boundaries from range discontinuities and changes in surface presence between neighboring rays, and establish correspondences $\mathcal M$ within each camera and neighborhood scale:
\begin{equation}
\operatorname{XIA}
=
g_{pres}\,
\frac{2T_{\mathcal M}}{B^C+B^L},
\label{eq:xmetric_xia}
\end{equation}
where $B^C$ and $B^L$ are the total weighted boundary strengths for camera and LiDAR, respectively, $T_{\mathcal M}$ is the matched amount discounted linearly with angular distance, and $g_{pres}$ is the weighted fraction of neighboring-ray pairs with matching surface-presence states across modalities at both endpoints. The boundary-overlap term $2T_{\mathcal M}/(B^C+B^L)$ is defined as one when $B^C+B^L=0$.

% The fraction is set to one when neither modality contains boundaries.
% Matching details are provided in Appendix~\ref{app:xmetric}.

Cross-modal Ordinal Consistency \textbf{(XOC)}.
Aligned boundaries do not necessarily imply consistent near--far relationships.
To further assess relative spatial structure, we compare range ordering for neighboring ray pairs $(\ell,\ell')\in\mathcal Q$. For modality $m\in\{C,L\}$, the label $\zeta_{\ell\ell'}^m\in\{-1,0,1\}$ indicates whether the first surface is closer, approximately equidistant, or farther than the second. Relation loss measures ordinal disagreement between modalities and assigns the maximum penalty to inconsistent surface presence. To prevent abundant flat regions from dominating, we compute weighted losses within ordinal categories, then average equally across categories and modalities:
\begin{equation}
\operatorname{XOC}
=
1-\frac12
\sum_{m\in\{C,L\}}
\frac{1}{|\mathcal Z_m|}
\sum_{k\in\mathcal Z_m}\bar d_k^{m,ord},
\label{eq:xmetric_xoc}
\end{equation}
where $\mathcal Z_m$ contains the labels occurring in modality $m$, and $\bar d_k^{m,ord}$ is the weighted mean relation loss for label $k$.
% Label construction and loss definitions are detailed in Appendix~\ref{app:xmetric}.

Cross-modal Distance Alignment Score \textbf{(XDAS)}.
Consistent local ordering can still conceal discrepancies in surface ranges. To assess pointwise range consistency, we use a bounded log-range error along corresponding rays and penalize missing surfaces, limiting the influence of extreme errors. For a ray $\ell$ with surfaces in both modalities, let $\rho_\ell^C$ and $\rho_\ell^L$ denote the camera-derived and LiDAR ranges. Its loss is
$d_\ell=\psi\!\left(|\log(\rho_\ell^C/\rho_\ell^L)|/\tau_d\right)$,
where $\tau_d>0$ is a fixed log-range error scale. The loss is one for one-sided surface presence and zero for two-sided absence. Weighted averaging over observable rays gives
\begin{equation}
\operatorname{XDAS}
=
1-
\frac{\sum_{\ell\in\Omega}w_\ell^{eval}d_\ell}
{\sum_{\ell\in\Omega}w_\ell^{eval}},
\label{eq:xmetric_xdas}
\end{equation}
where $\Omega$ contains image-observable rays within the calibrated domain, and $w_\ell^{eval}$ is the weight of ray $\ell$, preserving each camera's predefined contribution.

Cross-modal Consistency \textbf{(XMC)}.
To balance the four complementary aspects, XMC uses their harmonic mean. Each component lies in $[0,1]$, with higher values indicating better consistency. Averaging XPD, XIA, XOC, and XDAS over frames within a clip gives $S_1,\ldots,S_4$, respectively:
\begin{equation}
\operatorname{XMC}
=
4/\left(\sum_{k=1}^{4}S_k^{-1}\right).
\label{eq:xmetric_xmc}
\end{equation}

XMC is zero if any component is zero. Each component score and XMC are averaged over clips within each scene, then equally across scenes. All scores are reported on a 0--100 scale. More details are provided in the \textit{\textcolor{magenta}{Appx.}}.
% missing-measurement handling is detailed in Appendix~\ref{app:xmetric}.
\begin{table}[!t]
    \centering
    \caption{\textbf{Camera generation on nuScenes.}
    Best results are in \textbf{bold}, second-best results are \underline{underlined}.}
    \label{tab:generation_quality}
    \footnotesize
    \begin{tabularx}{\columnwidth}{Xccc}
        \toprule
        \textbf{Method} & \textbf{Venue} & \textbf{FID} $\downarrow$ & \textbf{FVD} $\downarrow$ \\
        \midrule
        \multicolumn{4}{l}{\textit{Camera-only generation}} \\
        DriveDreamer~\cite{15-drivedreamer}
        & ECCV'2024 & 14.90 & 340.80 \\
        Panacea~\cite{19-panacea}
        & CVPR'2024 & 16.96 & 139.00 \\
        Drive-WM~\cite{20-drivingwm}
        & CVPR'2024 & 15.80 & 122.70 \\
        MagicDrive~\cite{17-magicdrive}
        & ICLR'2024 & 16.20 & -- \\
        DriveDreamer-2~\cite{16-drivedreamer2}
        & AAAI'2025 & 11.20 & 55.70 \\
        MagicDrive-V2~\cite{18-magicdrivev2}
        & ICCV'2025 & 20.91 & 94.84 \\
        \midrule
        \multicolumn{4}{l}{\textit{Multimodal generation}} \\
        X-Drive~\cite{1-x-drive}
        & ICLR'2025 & 17.37 & -- \\
        UniScene~\cite{6-uniscene}
        & CVPR'2025 & 6.12 & 70.52 \\
        OmniGen~\cite{2-omnigen}
        & ACM MM'2025 & 21.01 & -- \\
        Genesis~\cite{3-genesis}
        & NeurIPS'2025 & 4.24 & 16.95 \\
        UniDriveDreamer~\cite{4-unidrivedreamer}
        & ECCV'2026 & \underline{2.81} & \underline{11.44} \\
        \rowcolor{ourscolor}
        \textbf{GMWorld (Ours)}
        & -- & \textbf{2.72} & \textbf{8.83} \\
        \bottomrule
    \end{tabularx}
\end{table}

\section{Experiments}
\label{sec:experiments}

\subsection{Experimental Details and Metrics}

\textbf{Implementation Details.}
We evaluate on nuScenes~\cite{27-nuscenes} using six-view images at $432\times768$ and two-channel LiDAR range--intensity maps at $32\times1024$. Each sequence contains 17 frames at 12 Hz, conditioned on first-frame observations, text, and scene layouts.

Following~\cite{4-unidrivedreamer}, we retain the 30-block DiT architecture of Wan2.1-T2V-1.3B~\cite{30-wan}, initializing the backbone and camera VAE from pretrained weights and training a separate LiDAR VAE. We train the joint model for 50k steps, then introduce the geometric modules and jointly optimize them with the backbone for 5k steps. \textit{Camera-to-LiDAR} and \textit{LiDAR-to-camera} BGI are inserted at blocks $\{6,16\}$ and $\{24,28\}$ (zero-indexed), with up to 128 and 32 candidates per query, respectively. BGI includes a null candidate and directional cosine schedules. 
% Inference uses 50 sampling steps and a classifier-free guidance scale of 3.0. 
X-Metric uses frozen UniDepthV2-ViT-L/14~\cite{28-unidepthv2} for image geometry estimation. More details are provided in the \textit{\textcolor{magenta}{Appx.}}.

% 还得讲一下lidar vae的实现细节
% X-Metric的实现细节，使用了预训练模型unidepthV2
% lr adam bt这些附录讲
% 实现细节一致的写follow，省得被质疑

\textbf{Evaluation Metrics.}
We evaluate camera generation using FID~\cite{8-fid} and FVD~\cite{9-fvd}, and LiDAR generation using MMD~\cite{11-mmd} and JSD~\cite{10-jsd}. Cross-modal geometric consistency is assessed using X-Metric and DAS~\cite{1-x-drive}. For downstream tasks, we report mAP and NDS~\cite{27-nuscenes} for 3D detection.

\subsection{Quantitative Results}

\textbf{Generation Quality.}
As shown in Tables~\ref{tab:generation_quality} and~\ref{tab:lidar_generation_quality}, GMWorld achieves the best results among the compared methods across all four metrics, with an FID of 2.72, an FVD of 8.83, an MMD of $0.13\times10^{-4}$, and a JSD of 0.027.
Compared with the results reported by UniDriveDreamer~\cite{4-unidrivedreamer}, GMWorld reduces FVD and MMD by 22.81\% and 51.85\%, respectively, improving both camera video quality and point cloud distribution fidelity. These results indicate that GMWorld can jointly generate high-quality multimodal data.

\begin{table}[!t]
    \centering
    \caption{\textbf{LiDAR generation on nuScenes.}
    Best results are in \textbf{bold}, second-best results are \underline{underlined}.}
    \label{tab:lidar_generation_quality}
    \footnotesize
    \setlength{\tabcolsep}{3pt}
    % MMD values are reported in units of 10^{-4}.
    \begin{tabularx}{\columnwidth}{Xccc}
        \toprule
        \textbf{Method} & \textbf{Venue}
        & \textbf{MMD}$^{\times 10^{-4}}$ $\downarrow$
        & \textbf{JSD} $\downarrow$ \\
        \midrule
        \multicolumn{4}{l}{\textit{LiDAR-only generation}} \\
        LiDARVAE~\cite{21-lidarvae}
        & IROS'2019 & 11.00 & -- \\
        LiDARGen~\cite{22-lidargen}
        & ECCV'2022 & 19.00 & 0.160 \\
        RangeLDM~\cite{23-rangeldm}
        & ECCV'2024 & 1.90 & 0.054 \\
        LiDARCrafter~\cite{24-lidarcrafter}
        & AAAI'2026 & 0.42 & \underline{0.031} \\
        \midrule
        \multicolumn{4}{l}{\textit{Multimodal generation}} \\
        X-Drive~\cite{1-x-drive}
        & ICLR'2025 & 1.20 & 0.052 \\
        UniScene~\cite{6-uniscene}
        & CVPR'2025 & 1.53 & 0.072 \\
        OmniGen~\cite{2-omnigen}
        & ACM MM'2025 & 2.94 & 0.105 \\
        UniDriveDreamer~\cite{4-unidrivedreamer}
        & ECCV'2026 & \underline{0.27} & 0.039 \\
        \rowcolor{ourscolor}
        \textbf{GMWorld (Ours)}
        & -- & \textbf{0.13} & \textbf{0.027} \\
        \bottomrule
    \end{tabularx}
\end{table}

\textbf{Cross-Modal Geometric Consistency.}
Table~\ref{tab:cross_modal_consistency} reports X-Metric and DAS~\cite{1-x-drive}. GMWorld achieves the highest scores across all X-Metric measures and the lowest DAS. Relative to UniDriveDreamer~\cite{4-unidrivedreamer}, it improves XMC by 2.94 points to 75.83 and XDAS by 5.30 points, while reducing DAS by 7.82\% to 0.860. These results indicate improved overall geometric consistency, with particularly clear gains in cross-modal distance alignment.

\begin{table}[t]
    \centering
    \caption{\textbf{Cross-modal geometric consistency.}
    Best in \textbf{bold}.}
    \label{tab:cross_modal_consistency}
    \footnotesize
    \setlength{\tabcolsep}{2pt}
    \renewcommand{\arraystretch}{1.1}
    \begin{tabularx}{\columnwidth}{Xccccc|c}
        \specialrule{\heavyrulewidth}{0pt}{0pt}
        \multirow{2}{*}{\textbf{Method}}
        & \multicolumn{4}{c}{\textbf{X-Metric}}
        & \multirow{2}{*}{\textbf{XMC} $\uparrow$}
        & \multirow{2}{*}{\textbf{DAS} $\downarrow$} \\
        \cline{2-5}
        & \textbf{XPD} $\uparrow$
        & \textbf{XIA} $\uparrow$
        & \textbf{XOC} $\uparrow$
        & \textbf{XDAS} $\uparrow$ & & \\
        \specialrule{\lightrulewidth}{0pt}{0pt}
        \shortstack[l]{MagicDrive-V2~\cite{18-magicdrivev2}\\+ RangeLDM~\cite{23-rangeldm}}
        & 67.26 & 66.35 & 53.08 & 41.85 & 54.79 & 1.781 \\
        UniScene~\cite{6-uniscene}
        & 69.46 & 63.64 & 56.86 & 47.00 & 57.56 & 1.267 \\
        UniDriveDreamer~\cite{4-unidrivedreamer}
        & 83.46 & 78.14 & 72.68 & 62.48 & 72.89 & 0.933 \\
        \rowcolor{ourscolor}
        \textbf{GMWorld (Ours)}
        & \textbf{85.91} & \textbf{79.75} & \textbf{73.74}
        & \textbf{67.78} & \textbf{75.83} & \textbf{0.860} \\
        \specialrule{\heavyrulewidth}{0pt}{0pt}
    \end{tabularx}
\end{table}

\subsection{Ablation Studies}

% \textbf{Ablation Study of Main Components.}
% We conduct an incremental ablation study on nuScenes, as shown in Table~\ref{tab:component_ablation}. G-PE reduces FVD from 14.336 to 8.863 while improving both LiDAR metrics; G-CG further reduces MMD and JSD. Adding BGI yields the lowest FVD of 8.694, whereas the full model with RGR achieves the best FID, MMD, and JSD. These results highlight the complementary effects of the proposed components on generation quality.

\textbf{Ablation Study of Main Components.}
We conduct an incremental ablation study on nuScenes, as shown in Table~\ref{tab:component_ablation}. RGP reduces FVD from 14.336 to 8.863 while improving FID and both LiDAR metrics. Adding BGI further improves all four metrics, yielding the lowest FVD of 8.694. The full model with RGR achieves the best FID, MMD, and JSD. These results support the effectiveness of the proposed geometric components in improving  generation quality.

\begin{table}[t]
    \centering
    \caption{\textbf{Ablation study of main components.}
    The baseline is a joint camera--LiDAR model trained for the same steps. 
    % \textbf{+ G-CG} adds the candidate graph and its sparse cross-modal interaction.
    Best results are in \textbf{bold}, second-best results are \underline{underlined}.
    }
    \label{tab:component_ablation}
    \footnotesize
    \setlength{\tabcolsep}{4pt}
    % Each row adds one component; G-PE + G-CG form RGP.
    \begin{adjustbox}{max width=1.0\columnwidth}
    \begin{tabular}{lcccc}
        \toprule
        \textbf{Configuration}
        & \textbf{FID} $\downarrow$
        & \textbf{FVD} $\downarrow$
        & \textbf{MMD}$^{\times 10^{-5}}$ $\downarrow$
        & \textbf{JSD}$^{\times 10^{-1}}$ $\downarrow$ \\
        \midrule
        Baseline
        & 3.264 & 14.336 & 2.068 & 0.427 \\
        + RGP
        & 2.773 & 8.863 & 1.360 & 0.294 \\
        % + G-CG
        % & 2.740 & 8.930 & 1.258 & 0.274 \\
        + BGI
        & \underline{2.731} & \textbf{8.694} & \underline{1.279} & \underline{0.279} \\
        \textbf{+ RGR (Ours)}
        & \textbf{2.722} & \underline{8.827} & \textbf{1.257} & \textbf{0.272} \\
        \bottomrule
    \end{tabular}
    \end{adjustbox}
\end{table}

\begin{figure*}[!t]
    \centering
    \includegraphics[width=\textwidth]{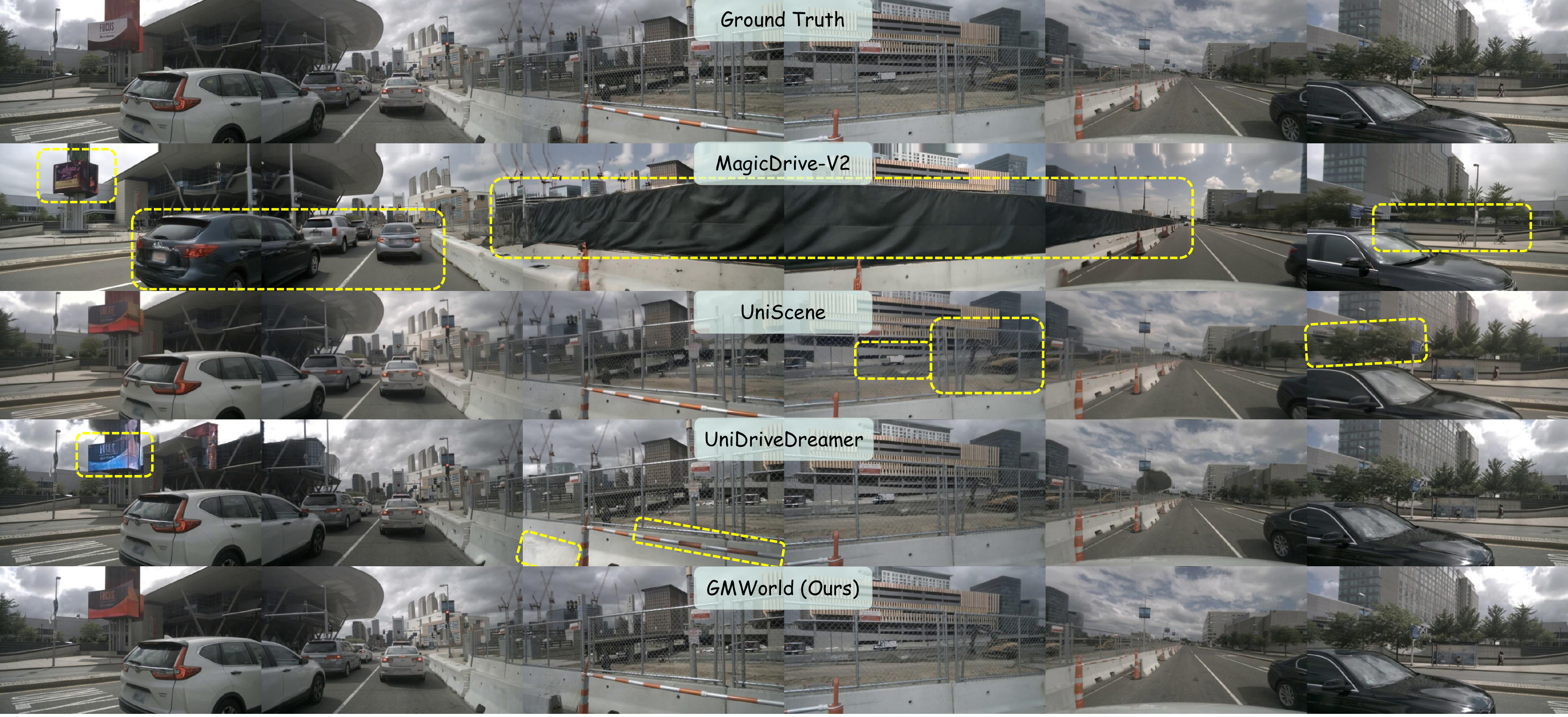}
    \caption{\textbf{Visualization of camera generation.} Yellow dashed boxes highlight differences in vehicles, roadside signs, fences, and barriers.}
    \label{fig:cam_vis}
\end{figure*}

\begin{figure}[!t]
    \centering
    \includegraphics[width=\columnwidth]{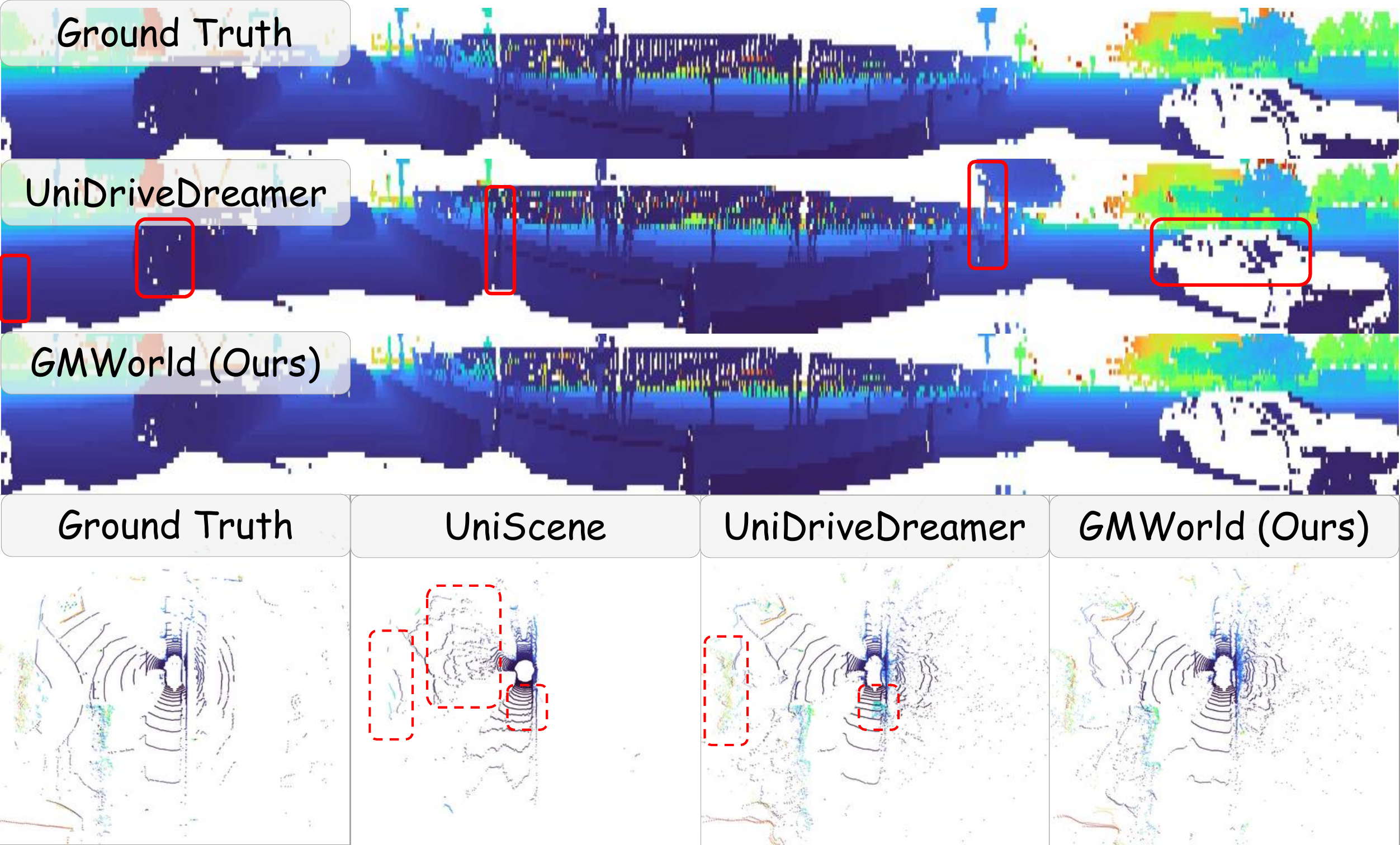}
    \caption{\textbf{Visualization of LiDAR generation.} Range-view maps (top) and bird's-eye view (BEV) point clouds (bottom). 
    % Red boxes highlight local structural differences.
    }
    \label{fig:lidar_vis}
\end{figure}

\textbf{Ablation Study of Interaction-Layer Placement.}
Table~\ref{tab:layer_positions} compares three placements with four interaction layers fixed. The default placement achieves the lowest FID, MMD, and JSD, while shifting the interactions later yields the lowest FVD. These results suggest that interaction placement affects the balance between video quality and point cloud fidelity. So we adopt the default placement to balance generation quality across the two modalities.

\begin{table}[t]
    \centering
    \caption{\textbf{Ablation study of interaction-layer placement.}
    $C$ and $L$ denote camera and LiDAR, respectively.
    Best results are in \textbf{bold}, second-best results are \underline{underlined}.}
    \label{tab:layer_positions}
    \scriptsize
    \setlength{\tabcolsep}{2.5pt}
    \renewcommand{\arraystretch}{1.12}
    \begin{tabular*}{\columnwidth}{@{\extracolsep{\fill}}lcccccc@{}}
        \toprule
        \textbf{Placement}
        & $\boldsymbol{C\!\rightarrow\!L}$
        & $\boldsymbol{L\!\rightarrow\!C}$
        & \textbf{FID} $\downarrow$
        & \textbf{FVD} $\downarrow$
        & \textbf{MMD}$^{\times 10^{-5}}$ $\downarrow$
        & \textbf{JSD}$^{\times 10^{-1}}$ $\downarrow$ \\
        \midrule
        Earlier
        & 4, 14 & 22, 26
        & \underline{2.749}
        & \underline{8.816}
        & \underline{1.299}
        & 0.284 \\
        Later
        & 7, 17 & 25, 29
        & 2.752
        & \textbf{8.738}
        & 1.304
        & \underline{0.279} \\
        Default
        & 6, 16 & 24, 28
        & \textbf{2.722}
        & 8.827
        & \textbf{1.257}
        & \textbf{0.272} \\
        \bottomrule
    \end{tabular*}
\end{table}

\textbf{Ablation Study of BGI Designs.}
Table~\ref{tab:bgi_ablation} examines the null candidate and directional time scheduling.
Removing the null candidate improves FVD but worsens MMD and JSD, revealing a trade-off between video quality and point-cloud fidelity. Constant scheduling slightly improves MMD but worsens the other metrics, increasing FVD from 8.827 to 9.031. Full BGI achieves the lowest FID and JSD. These results support the combined design for balancing generation quality across camera and LiDAR modalities.

\begin{table}[t]
    \centering
    \caption{\textbf{Ablation study of BGI designs.}
    Constant scheduling matches the cosine schedule's expected strength.
    % Best results are in \textbf{bold}, second-best results are \underline{underlined}.
    }
    \label{tab:bgi_ablation}
    \footnotesize
    \setlength{\tabcolsep}{4pt}
    % All other components and residual magnitude control are retained.
    \begin{adjustbox}{max width=\columnwidth}
    \begin{tabular}{lcccc}
        \toprule
        \textbf{Configuration}
        & \textbf{FID} $\downarrow$
        & \textbf{FVD} $\downarrow$
        & \textbf{MMD}$^{\times 10^{-5}}$ $\downarrow$
        & \textbf{JSD}$^{\times 10^{-1}}$ $\downarrow$ \\
        \midrule
        w/o null candidate
        & \underline{2.723}
        & \textbf{8.760}
        & 1.273
        & 0.278 \\
        Constant schedule
        & 2.729
        & 9.031
        & \textbf{1.246}
        & \underline{0.274} \\
        \textbf{Full BGI}
        & \textbf{2.722}
        & \underline{8.827}
        & \underline{1.257}
        & \textbf{0.272} \\
        \bottomrule
    \end{tabular}
    \end{adjustbox}
\end{table}

\subsection{Qualitative Results}

\textbf{Visualization of Camera Generation.}
Figure~\ref{fig:cam_vis} compares generated images across camera views, highlighting differences in vehicle appearance, roadside signs, and fence and barrier geometry. MagicDrive-V2~\cite{18-magicdrivev2} alters the fence appearance, while UniDriveDreamer~\cite{4-unidrivedreamer} introduces local distortions along roadside barriers. GMWorld faithfully preserves vehicle shapes and surrounding structures in the reference scene, with clearer object contours and more consistent road layouts across views. These results complement the quantitative evaluation, indicating improved preservation of local details and scene structure.

\textbf{Visualization of LiDAR Generation.}
Figure~\ref{fig:lidar_vis} compares generated point clouds in range view and BEV. In range view, GMWorld more faithfully preserves vehicle silhouettes and thin vertical structures, exhibiting fewer local distortions than UniDriveDreamer~\cite{4-unidrivedreamer} in the highlighted regions. 
In BEV, GMWorld better maintains the reference layout, with clearer scan patterns on road surfaces and more distinct roadside structures, demonstrating its geometric fidelity. More visualizations are provided in the \textit{\textcolor{magenta}{Appx.}}.

% \textbf{Visualization of LiDAR Generation.}
% Figure~\ref{fig:lidar_vis} compares generated point clouds in range view and bird's-eye view (BEV). In range view, GMWorld better preserves vehicle silhouettes and thin vertical structures, with fewer local distortions than UniDriveDreamer~\cite{4-unidrivedreamer} in the highlighted regions.
% In BEV, GMWorld better maintains the reference layout, with clearer road surface scan patterns and more distinct roadside structures, demonstrating its geometric fidelity. More visualizations are provided in the \textit{\textcolor{magenta}{Appx.}}.

\subsection{Downstream Experiments}

We evaluate the utility of data generated by GMWorld for multimodal 3D detection. BEVFusion~\cite{29-bevfusion} serves as the downstream detector. As shown in Table~\ref{tab:downstream_detection}, adding 8k generated samples improves mAP and NDS by 0.46 and 0.25 percentage points, respectively, while adding 12k samples increases these gains to 0.54 and 0.33 points. These results indicate that GMWorld-generated data can supplement real observations to improve downstream perception.

\begin{table}[t]
    \centering
    \caption{\textbf{Data augmentation for 3D detection.}
    Generated samples are added to real training data.}
    \label{tab:downstream_detection}
    \small
    \setlength{\tabcolsep}{5pt}
    \begin{adjustbox}{max width=\columnwidth}
    \begin{tabular}{lcc}
        \toprule
        \textbf{Training Data}
        & \textbf{mAP} $\uparrow$
        & \textbf{NDS} $\uparrow$ \\
        \midrule
        Real data only
        & 68.52 & 71.38 \\
        Real + 8k generated samples
        & \underline{68.98} & \underline{71.63} \\
        Real + 12k generated samples
        & \textbf{69.06} & \textbf{71.71} \\
        \bottomrule
    \end{tabular}
    \end{adjustbox}
\end{table}
\section{Conclusion}
\label{sec:conclusion}

In this paper, we propose \textbf{GMWorld}, a geometry-aware framework for joint camera and LiDAR generation. To establish geometric correspondence, RGP constructs geometric candidates to guide bidirectional information exchange in BGI, while RGR refines correspondences through reliability feedback during training, improving camera--LiDAR geometric consistency. Moreover, we introduce \textbf{X-Metric} to evaluate cross-modal geometric consistency, including regional distributions, boundary alignment, local range ordering, and pointwise range consistency. Experiments on nuScenes show that GMWorld generates high-quality, geometrically consistent multimodal data and improves downstream task performance. Overall, GMWorld shows potential for data generation in autonomous driving simulators.

\textbf{Limitation.}
We currently focus on joint camera and LiDAR generation under given conditions. Future work could explore interactive generation driven by agent actions.

\section*{LLM Usage Statement}
We used OpenAI's ChatGPT (GPT) to assist with editing and refining author-produced content, including improving language clarity, organization, and academic expression. The authors retain full responsibility for the accuracy, originality, and integrity of all submitted content, including AI-assisted revisions, scientific claims, and conclusions.
\\
% \input{sec/X_suppl}
% \clearpage
{
    \small
    \bibliographystyle{ieeenat_fullname}
    \bibliography{main}
}

% WARNING: do not forget to delete the supplementary pages from your submission 
\clearpage
\setcounter{page}{1}
\maketitlesupplementary

% Supplementary section and object numbering.
\setcounter{section}{0}
\renewcommand{\thesection}{\Alph{section}}

\setcounter{figure}{0}
\setcounter{table}{0}
\setcounter{equation}{0}
\renewcommand{\thefigure}{S\arabic{figure}}
\renewcommand{\thetable}{S\arabic{table}}
\renewcommand{\theequation}{S\arabic{equation}}

% A local contents list avoids including the main-paper sections.
\section*{Contents}

\begin{enumerate}
    \item[\textbf{A.}]
    Evaluation Metrics
    (Section~\ref{sec:supp_metrics})

    \item[\textbf{B.}]
    Additional Implementation Details
    (Section~\ref{sec:supp_implementation})

    \item[\textbf{C.}]
    Additional Ablation Studies
    (Section~\ref{sec:supp_ablations})

    \item[\textbf{D.}]
    Additional Qualitative Results
    (Section~\ref{sec:supp_qualitative})
\end{enumerate}

% ============================================================
% A. Evaluation Metrics
% ============================================================

\section{Evaluation Metrics}
\label{sec:supp_metrics}

\subsection{Single-Modal Fidelity Metrics}
\label{sec:supp_fidelity}

We evaluate camera fidelity using FID~\cite{36-fid-ref} and FVD~\cite{37-fvd-ref}, and LiDAR fidelity using MMD~\cite{11-mmd} and JSD~\cite{10-jsd}. Lower is better for all metrics. Subscripts $r$ and $g$ denote real and generated data, respectively.

\textbf{Fr\'echet Inception Distance (FID).}
FID~\cite{36-fid-ref} compares real and generated image distributions in Inception-v3 feature space. Following HorizonDrive~\cite{35-horizondrive}, we truncate images to 8-bit values and resize them to $299\times299$ to extract 2048-dimensional features. Features from all camera views and all 17 frames per sequence are pooled separately for real and generated data. Let $\boldsymbol{\mu}_{r/g}^{\mathrm{FID}}$ and $\boldsymbol{\Sigma}_{r/g}^{\mathrm{FID}}$ denote their means and covariances, with covariance normalized by the image count minus one. Then
\begin{equation}
\begin{aligned}
\operatorname{FID}={}&\|\boldsymbol{\mu}_r^{\mathrm{FID}}-\boldsymbol{\mu}_g^{\mathrm{FID}}\|_2^2\\
&+\operatorname{Tr}\!\Bigl(\boldsymbol{\Sigma}_r^{\mathrm{FID}}+\boldsymbol{\Sigma}_g^{\mathrm{FID}}-2(\boldsymbol{\Sigma}_r^{\mathrm{FID}}\boldsymbol{\Sigma}_g^{\mathrm{FID}})^{1/2}\Bigr),
\end{aligned}
\label{eq:supp_fid}
\end{equation}
where $\operatorname{Tr}$ denotes the matrix trace.

% \textbf{Fr\'echet Video Distance (FVD).}
% FVD~\cite{37-fvd-ref} uses the same Fr\'echet form as Eq.~\eqref{eq:supp_fid}, replacing image statistics with I3D video statistics. Following StyleGAN-V~\cite{38-stylegan}, we round frames to 8-bit values and resize each full frame to $224\times224$ to extract 400-dimensional features. 
% % Each camera's complete 17-frame sequence, including the first-frame conditioning position, forms one sample. 
% Samples are pooled across cameras, with covariance normalized by the video sample count.

\textbf{Fr\'echet Video Distance (FVD).} FVD~\cite{37-fvd-ref} applies Eq.~\eqref{eq:supp_fid} to I3D features. Following StyleGAN-V~\cite{38-stylegan}, frames are rounded to 8-bit values and resized to $224\times224$ for 400-dimensional features. Each camera's full 17-frame clip, including the conditioning frame, forms one sample. Samples are pooled across cameras; covariance is normalized by sample count.

\textbf{Maximum Mean Discrepancy (MMD).}
MMD~\cite{11-mmd} compares real and generated point-cloud occupancy distributions. Following LiDARDM~\cite{39-lidardm}, we voxelize each frame within $[-50,50)\times[-50,50)\times[-3.23,3.77)$~m using binary occupancy and voxel size $0.15625\times0.15625\times0.2$~m. Adaptive average pooling produces a $1\times100\times100$ grid, which is flattened and normalized to unit $L_1$ norm per frame. Using a Gaussian kernel $k_{\mathrm{MMD}}$ with bandwidth 0.5, we compute
\begin{equation}
\widehat{\operatorname{MMD}}^{\,2}
=\langle k_{\mathrm{MMD}}\rangle_{rr}
+\langle k_{\mathrm{MMD}}\rangle_{gg}
-2\langle k_{\mathrm{MMD}}\rangle_{rg},
\label{eq:supp_mmd}
\end{equation}
where brackets average all ordered sample pairs, including within-set self-pairs. Tables report this squared estimate as MMD, without taking a square root.
% We report this biased squared estimator as MMD without taking a square root.
% % ; table-specific scaling is indicated where applicable.

\textbf{Jensen--Shannon Distance (JSD).}
JSD~\cite{10-jsd} compares aggregate occupancy distributions. We sum the pooled occupancy vectors before per-frame normalization within each set, then normalize each sum to unit $L_1$ norm to obtain $\boldsymbol{\pi}_r^{\mathrm{JSD}}$ and $\boldsymbol{\pi}_g^{\mathrm{JSD}}$. With $\boldsymbol{\pi}_{\mathrm{mix}}^{\mathrm{JSD}}=(\boldsymbol{\pi}_r^{\mathrm{JSD}}+\boldsymbol{\pi}_g^{\mathrm{JSD}})/2$, we follow LiDARDM~\cite{39-lidardm} and compute
\begin{equation}
\operatorname{JSD}
=\left[\frac{1}{2}\sum_{s\in\{r,g\}}D_{\mathrm{KL}}\!\left(\boldsymbol{\pi}_s^{\mathrm{JSD}}\middle\|\boldsymbol{\pi}_{\mathrm{mix}}^{\mathrm{JSD}}\right)\right]^{1/2}.
\label{eq:supp_jsd}
\end{equation}
Natural logarithms are used, zero-probability terms contribute zero, and any display scaling is indicated in the corresponding table.

% Standalone-supplement subsection: no main-paper equation labels are required.
% Requires amsmath and a bibliography containing 28-unidepthv2.

\subsection{Cross-Modal Geometric Consistency Metrics}
\label{sec:supp_cross_modal}
\label{app:xmetric}

X-Metric compares camera and LiDAR geometry through regional range distributions (XPD), boundary alignment (XIA), local range ordering (XOC), and pointwise range agreement (XDAS). We first place both modalities on common rays, correct systematic image-range bias, and select a fixed reliable domain before computing these scores and their aggregate, XMC. All logarithms are natural; scores lie in $[0,1]$ and are reported on a 0--100 scale.

\textbf{Common Rays and Observability.}
To compare the same physical directions, we express image geometry along registered LiDAR beams. Frozen UniDepthV2-ViT-L/14~\cite{28-unidepthv2} estimates Euclidean ranges along camera rays. We back-project valid pixels and triangulate neighboring samples, rejecting triangles with vertex log-range spans above 0.1 to avoid bridging large range jumps. Sensor calibration and acquisition-time ego poses transform these surfaces into LiDAR coordinates under a static-scene assumption. Each beam uses its nearest positive surface intersection as the image-derived range and its native first return as the LiDAR range. Camera assignment minimizes the distance between the beam's projection at infinity and the normalized image center and is fixed across methods.

Within $[0.5,90]$~m, an image-derived intersection indicates surface presence; an intersection beyond 90~m indicates absence within the interval. Missing intersections or ranges below 0.5~m are unobservable and excluded. LiDAR presence requires a native first return within the interval. For modality $m\in\{C,L\}$, $\rho_\ell^m$ and $\chi_\ell^m\in\{0,1\}$ denote range and presence. Calibration updates presence states without restoring initially unobservable rays.

\textbf{Calibration and Evaluation Weights.}
To reduce systematic image-range bias, we fit calibration to real pairs from the nuScenes validation split also used for evaluation and keep it fixed across methods. Each camera receives an additive log-range correction equal to the weighted median of LiDAR minus image log-range. This requires at least 128 pairs from at least three frames, with no frame contributing more than half the weight.

Real observations also define a fixed domain where image geometry is sufficiently reliable. We use $10^\circ$ camera--azimuth--elevation cells, falling back to camera--elevation and camera-level statistics when support is insufficient. The finest level with at least 16 reference samples from at least three frames is selected. Retained cells require observability $\geq0.8$ and presence agreement $\geq0.9$ within each observed image-presence category. Camera log-bias magnitude must be $\leq0.15$, and local and camera-level 68.27th percentiles of absolute corrected log-range residuals must be $\leq0.25$. Missing local residual statistics use camera statistics; supported but unreliable cells are excluded without fallback.

Evaluation weights preserve each camera's total contribution despite changes in observable-ray counts. With unit base weights, each observable ray from camera $c$ receives $w_\ell^{\mathrm{eval}}=N_c/n_c$, where $N_c$ and $n_c>0$ are its registered and currently observable ray counts in the fixed evaluation domain. Camera totals may differ, and the observable set $\Omega$ may differ across methods.

\textbf{Cross-modal Patchwise Distribution (XPD).}
We use XPD to compare regional surface presence and range distributions without requiring pointwise matches. We partition the fixed domain into azimuth--elevation cells of widths $8^\circ$, $16^\circ$, and $32^\circ$, independently of evaluated ranges and observability. Cells with fewer than 16 registered rays merge into the nearest sufficiently populated same-camera cell by mean unit-direction distance; if none qualifies, the camera forms one region.

For region $a$, let $M_a$ be the total observable-ray weight, $\pi_a^m$ the weighted presence fraction, and $Q_a^m(\nu)$ the weighted log-range quantile among present surfaces. With $\psi(x)=x^2/(1+x^2)$ and $\tau_p=0.3$,
\begin{equation}
\begin{aligned}
d_a^{PD}={}&|\pi_a^C-\pi_a^L|\\
&+\min(\pi_a^C,\pi_a^L)\int_0^1\psi\!\left(\frac{|Q_a^C(\nu)-Q_a^L(\nu)|}{\tau_p}\right)d\nu.
\end{aligned}
\label{eq:app_xpd_discrepancy}
\end{equation}

The two terms measure surface presence and range-distribution disagreement, respectively. Quantile weights are normalized over present surfaces; the second term vanishes if either modality has none. Integration is exact over the combined cumulative-weight breakpoints. XPD is one minus the discrepancy averaged by $M_a$ within individual scales and equally across scales.

\textbf{Cross-modal Interface Alignment (XIA).}
XIA checks whether surface-presence transitions and range discontinuities occur at corresponding locations. XIA and XOC share neighboring-ray pairs at separations of $1^\circ$, $2^\circ$, and $4^\circ$. Four fixed tangential targets per ray and scale select nearest same-camera registered rays within 0.45 times the target separation. We remove self-pairs and within-scale duplicates, order endpoints by registered index, and retain pairs with two calibrated, image-observable endpoints. Pair weights sum endpoint ray weights divided by their respective graph degrees, are normalized within scales and averaged over nonempty scales, then rescaled to preserve each camera's registered weight.

For two present endpoints, boundary strength rises linearly from zero to one over absolute log-range differences of 0.1--0.2, with clipping outside this interval. Strength is one for exactly one present endpoint and zero for two absent endpoints. Boundary mass is strength times pair weight.

Matches require the same camera and scale, midpoint separation $\leq0.5^\circ$, and absolute orientation inner product $\geq0.5$. Midpoints and orientations are normalized sums and differences of endpoint unit directions. Candidates are processed by increasing angular distance with index-based tie-breaking. Each consumes the smaller remaining mass from both sides, with its contribution discounted linearly to zero at $0.5^\circ$. Summing across cameras and scales gives discounted matched mass $T_{\mathcal M}$ and boundary masses $B^C,B^L$. Then $\mathrm{XIA}=g_{\mathrm{pres}}\,2T_{\mathcal M}/(B^C+B^L)$, where $g_{\mathrm{pres}}$ is the weighted fraction of pairs with matching presence states at both endpoints. The overlap factor is one when $B^C+B^L=0$.

\textbf{Cross-modal Ordinal Consistency (XOC).}
XOC checks whether neighboring directions retain the same near--far ordering. The shared ordered pairs receive closer, tied, or farther labels from signed log-range differences, with absolute differences $\leq0.05$ treated as ties. Absent endpoints use 90~m for labeling while retaining their presence states. Matching labels incur zero loss, a tie in exactly one modality incurs 0.5, and opposite nonzero labels incur one. Any endpoint presence mismatch overrides the ordinal loss with one. To prevent frequent categories from dominating, we group losses separately by camera and LiDAR labels. Each grouping uses weighted means within observed categories and an equal average across categories. XOC is one minus the mean of the two grouping results.

\textbf{Cross-modal Distance Alignment Score (XDAS).}
XDAS compares calibrated ranges along each common ray. For two present surfaces, $d_\ell=\psi(|\log(\rho_\ell^C/\rho_\ell^L)|/\tau_d)$ with fixed $\tau_d=0.1$. Loss is one for one-sided presence and zero for two-sided absence. XDAS is one minus the mean loss over $\Omega$, weighted by $w_\ell^{\mathrm{eval}}$.

\begin{table*}[t]
\centering
\caption{\textbf{Prompts for multi-view scene captioning.} Condensed instructions and a training example.}
\label{tab:gmw_caption_prompts}
\begingroup
\definecolor{gmwCaptionInk}{HTML}{305643}
\definecolor{gmwCaptionHead}{HTML}{DFEDE2}
\definecolor{gmwCaptionLabel}{HTML}{F3F8F3}
\definecolor{gmwCaptionRule}{HTML}{A9C4B1}
\setlength{\tabcolsep}{8pt}
\small
\arrayrulecolor{gmwCaptionRule}
\newcommand{\gmwCaptionTerm}[1]{\textcolor{gmwCaptionInk}{\bfseries #1}}
\begin{tabularx}{\linewidth}{>{\columncolor{gmwCaptionLabel}\raggedright\arraybackslash}p{0.205\linewidth} >{\raggedright\arraybackslash}X}
\hline
\rowcolor{gmwCaptionHead}
\rule{0pt}{2.6ex}\gmwCaptionTerm{Stage} & \gmwCaptionTerm{Prompt Instructions} \\[0.6ex]
\rule{0pt}{2.8ex}\gmwCaptionTerm{Per-view Description} &
Describe the view from the specified camera in 1--2 factual sentences (up to 40 words). For visible vehicles, pedestrians, and cyclists, give their type, color if clear, position and distance relative to the ego vehicle, and action. Mention visible traffic light states, nontrivial lane layouts, and relevant static features. \\[0.8ex]
\hline
\rule{0pt}{2.8ex}\gmwCaptionTerm{Cross-view Fusion} &
From the six labeled descriptions, infer \texttt{Time} and \texttt{Weather} for the scene. Write one line per camera in this order: front, front-left, front-right, rear, rear-left, rear-right. Begin each line with its camera orientation and retain only details visible in that view. Aim for at most 25 words after each orientation phrase and 170 words in total. \\[0.8ex]
\hline
\rule{0pt}{2.8ex}\gmwCaptionTerm{Caption Excerpt} &
\texttt{Time: Daytime Weather: Sunny}\newline
\texttt{cam\_front:} \textquotedblleft The camera is facing forward. A white tanker truck is on the left lane mid-distance. A red traffic light is ahead at the intersection. [\ldots]\textquotedblright \\[0.8ex]
\hline
\end{tabularx}
\arrayrulecolor{black} % 必须在退出分组前恢复表格线颜色
\endgroup
\end{table*}

\textbf{Cross-modal Consistency (XMC) and Aggregation.}
We average each component over frames within a clip to obtain $S_1,\ldots,S_4$. XMC uses their harmonic mean, $4/(\sum_{k=1}^4S_k^{-1})$, to limit compensation for a low component, and is zero if any component is zero. With complete measurements and default equal weights, each component and XMC are averaged separately over clips within scenes, then equally across scenes.

All frame scores are missing if the fixed domain is empty, any represented camera has no observable rays, or the domain contains no observable image-derived surface. XIA/XOC additionally require observable pairs in every represented camera and at least eight overall. Each component averages its available frames with renormalized weights; clip XMC requires all four component averages, potentially from different frame subsets. Dataset aggregation renormalizes nominal scene--clip weights over available clips separately for each score, so missingness can alter effective scene contributions. Measured zeros are retained.

Table~\ref{tab:xmetric_availability} reports score availability, computed as one minus the missing fraction. Availability reflects sufficient evidence for computation, not geometric agreement. A valid frame may still contain unobservable rays. MagicDrive-V2 + RangeLDM combines independently generated camera and LiDAR outputs, which can provide observable geometry even without scene correspondence. High availability is compatible with its lower XMC.

X-Metric measures agreement on calibrated, image-observable geometry; agreement alone does not guarantee geometric correctness, since both representations can share the same errors. Scores can also be affected by image-range estimation errors, differences in observable rays, and object motion not accounted for by static-scene compensation.

\begin{table}[t]
\centering
\caption{\textbf{Score availability for X-Metric.} Availability is evaluated on the val set. XMC scores are reported on a 0--100 scale.}
% \caption{\textbf{Score availability for X-Metric.} Component availability uses 31,807 frames; XMC availability uses 1,871 clips. XMC scores use a 0--100 scale.}
\label{tab:xmetric_availability}
\begingroup
\footnotesize
\setlength{\tabcolsep}{3pt}
\renewcommand{\arraystretch}{1.25}
\renewcommand{\tabularxcolumn}[1]{m{#1}}
\begin{tabularx}{\columnwidth}{@{}>{\raggedright\arraybackslash}X *{4}{>{\centering\arraybackslash}m{0.155\columnwidth}}@{}}
\toprule
& \multicolumn{3}{c}{\textbf{Score availability (\%)}} & \\
\cmidrule(lr){2-4}
\textbf{Method} & XPD/XDAS & XIA/XOC & XMC clips & \textbf{XMC} $\uparrow$ \\
\midrule
\shortstack[l]{MagicDrive-V2\\+ RangeLDM} & 99.91\% & 99.63\% & 99.89\% & 54.79 \\
UniScene & 99.57\% & 99.22\% & 99.73\% & 57.56 \\
UniDriveDreamer & 99.58\% & 99.24\% & 99.84\% & 72.89 \\
\textbf{\textit{GMWorld}} & \textit{99.65\%} & \textit{99.37\%} & \textit{99.79\%} & \textbf{\textit{75.83}} \\
\bottomrule
\end{tabularx}
\endgroup
\end{table}

\textbf{Depth Alignment Score (DAS).}
\label{sec:supp_das}
DAS~\cite{1-x-drive} evaluates cross-modal alignment through disparity differences. We project LiDAR points into each camera view using sensor calibration and convert valid projected depths into disparities. Following X-Drive~\cite{1-x-drive}, these are compared with image-estimated disparities after scale-and-shift normalization. We compute the mean absolute disparity error over valid projected pixels in each view and average the resulting errors equally over valid frame--view pairs. Lower DAS indicates better alignment.

\begin{table*}[!t]
    \centering
    \caption{\textbf{Interaction-scale ablation.}
    Interaction blocks use zero-based indices.
    Budgets specify the maximum number of source candidates per query, in camera-to-LiDAR / LiDAR-to-camera order.
    Best results are in \textbf{bold}, second-best results are \underline{underlined}.}
    \label{tab:supp_interaction_scale}
    \footnotesize
    \setlength{\tabcolsep}{5pt}
    \renewcommand{\arraystretch}{1.08}
    \begin{tabular}{@{}lccccccc@{}}
        \toprule
        \textbf{Layers}
        & \textbf{Camera-to-LiDAR blocks}
        & \textbf{LiDAR-to-camera blocks}
        & \textbf{Budget}
        & \textbf{FID} $\downarrow$
        & \textbf{FVD} $\downarrow$
        & \textbf{MMD}$^{\times 10^{-4}}$ $\downarrow$
        & \textbf{JSD} $\downarrow$ \\
        \midrule
        2
        & $\{16\}$ & $\{28\}$ & 128/32
        & 2.7417 & 8.7495
        & \underline{0.1259} & \underline{0.0274} \\
        8
        & $\{4,6,14,16\}$ & $\{22,24,26,28\}$ & 128/32
        & \textbf{2.7170} & \underline{8.6756}
        & 0.1294 & 0.0278 \\
        4
        & $\{6,16\}$ & $\{24,28\}$ & 64/16
        & 2.7289 & 8.7425
        & 0.1273 & 0.0275 \\
        4
        & $\{6,16\}$ & $\{24,28\}$ & 256/64
        & 2.7427 & \textbf{8.6591}
        & 0.1276 & 0.0279 \\
        \midrule
        \rowcolor{ourscolor}
        \textbf{4 (default)}
        & $\{6,16\}$ & $\{24,28\}$ & 128/32
        & \underline{2.7220} & 8.8267
        & \textbf{0.1257} & \textbf{0.0272} \\
        \bottomrule
    \end{tabular}
\end{table*}

\begin{table}[!t]
    \centering
    \caption{\textbf{RGR ablation.}
    Comparison of training-time feedback and token-wise reliability modulation.
    Best results are in \textbf{bold}, second-best results are \underline{underlined}.}
    \label{tab:supp_rgr_ablation}
    \footnotesize
    \setlength{\tabcolsep}{3pt}
    % MMD values are reported in units of 10^{-4}.
    \begin{tabularx}{\columnwidth}{>{\raggedright\arraybackslash}Xcccc}
        \toprule
        \textbf{Configuration}
        & \textbf{FID} $\downarrow$
        & \textbf{FVD} $\downarrow$
        & \textbf{MMD}$^{\times 10^{-4}}$ $\downarrow$
        & \textbf{JSD} $\downarrow$ \\
        \midrule
        w/o RGR feedback
        & 2.7314
        & \textbf{8.6935}
        & 0.1279
        & 0.0279 \\
        w/o token-wise reliability
        & \underline{2.7221}
        & \underline{8.7596}
        & \underline{0.1273}
        & \underline{0.0278} \\
        \rowcolor{ourscolor}
        \textbf{Full RGR}
        & \textbf{2.7220}
        & 8.8267
        & \textbf{0.1257}
        & \textbf{0.0272} \\
        \bottomrule
    \end{tabularx}
\end{table}

% ============================================================
% B. Additional Implementation Details
% ============================================================

\section{Additional Implementation Details}
\label{sec:supp_implementation}

% \subsection{Multi-View Scene Captioning}
% \label{sec:supp_multiview_captioning}
\textbf{Multi-View Camera Scene Captioning.}
For each nuScenes keyframe, \texttt{qwen3-vl-plus} independently describes the six camera views, covering visible road users, their relative positions, distances and actions, and traffic and roadside features. A second, text-only call combines these descriptions into a shared time-and-weather header and concise entries labeled by camera orientation. The resulting caption supplies umT5 with scene-wide and view-specific conditions for joint multimodal generation. Table~\ref{tab:gmw_caption_prompts} provides the prompts and an example excerpt.

\textbf{Implementation Details.}
The LiDAR VAE is initialized from Wan2.1~\cite{30-wan}, adapted to two-channel range--intensity maps, and trained for 50k steps at learning rate $5\times10^{-5}$. Following UniDriveDreamer~\cite{4-unidrivedreamer}, we repeat each row of both channels and range-view layouts four times ($32\times1024\to128\times1024$) and adopt Unified Latent Anchoring (ULA). VAE training uses range/intensity weighted $L_1$, mean KL, and range-only VGG16 LPIPS with coefficients $(1,1,0.01,0.3)$. Both $L_1$ terms share target-range weights ($0.1$ for normalized ranges $\geq0.999$, otherwise $1$), normalized by their sum. Projected layout latents are concatenated channel-wise with corresponding data latents; camera and LiDAR tokens are concatenated sequence-wise for the shared DiT. Both joint-generation stages freeze the VAEs and use AdamW with zero weight decay and global batch size eight. Baseline training uses learning rate $2\times10^{-5}$; geometric fine-tuning uses $5\times10^{-4}$ for G-PE, BGI, and the RGR head, and $2\times10^{-6}$ elsewhere. Inference uses 50 uniform Euler steps and CFG scale 3.0 for both modalities. For point-cloud and X-Metric evaluation, decoded maps are averaged over consecutive four-row groups to recover the native $32\times1024$ grid, then back-projected using calibrated scan directions.
% The reference branch retains first-frame and geometry conditions while zeroing layout and text inputs.

\textbf{Geometric Correspondence and Range Supervision.}
RGP samples 32 log-spaced distances from 2 to 100\,m (inclusive) along each scan ray. RGR uses these as bin centers, with reliability thresholds $H_0=0.35$ and $\sigma_0=12$\,m. At frames $0,4,8,12,16$, each LiDAR token receives supervision from a $4\times16$ patch of the native $32\times1024$ grid. A token is valid ($y_i=1$) if at least four original cells have finite ranges in $[2,100)$\,m and their 90th--10th percentile span is at most 10\,m. For valid tokens, $r_i^*$ is the lower median of these ranges, and $k_i^*$ indexes the nearest bin center in log range. The auxiliary loss, weighted by $\lambda_r=0.02$, is
\[
\mathcal L_{\mathrm{range}}=\mathcal L_{\mathrm{reg}}+\mathcal L_{\mathrm{bin}}+0.1\bigl(\mathcal L_{\mathrm{scale}}+\mathcal L_{\mathrm{valid}}\bigr).
\]

Over valid tokens, $\mathcal L_{\mathrm{reg}}$, $\mathcal L_{\mathrm{bin}}$, and $\mathcal L_{\mathrm{scale}}$ respectively average the smooth $L_1$ loss ($\beta=1$) between $\mu_i$ and $r_i^*$, the bin loss $-\log p_{i,k_i^*}$, and the scale loss $\mathrm{sg}(|\mu_i-r_i^*|)/\sigma_i+\log\sigma_i$. Here $\mu_i$ is the predicted mean range, $\sigma_i$ is the predicted range standard deviation clipped to $[0.5,50]$\,m, and $\mathrm{sg}$ stops gradients. The validity loss $\mathcal L_{\mathrm{valid}}$ averages binary cross-entropy over all tokens. Detaching the input LiDAR features confines auxiliary gradients to the RGR head.

% ============================================================
% C. Additional Ablation Studies
% ============================================================

\section{Additional Ablation Studies}
\label{sec:supp_ablations}

% All variants are independently trained for 5k steps from the same first-stage checkpoint and evaluated using the same data and sampling settings. RGR feedback is disabled at inference for all variants.

% \subsection{Interaction Scale}
% \label{sec:supp_interaction_scale}
\textbf{Interaction Scale.}
Table~\ref{tab:supp_interaction_scale} compares interaction-layer configurations and candidate budgets, all trained with full RGR. The eight-layer configuration achieves the lowest FID, while a candidate budget of 256/64 yields the lowest FVD. The default configuration achieves the lowest MMD and JSD and the second-lowest FID, although its FVD is slightly higher. We therefore retain four interaction layers and a budget of 128/32 for their strong LiDAR fidelity and competitive image quality.

% \subsection{Reliability-aware Geometric Refinement}
% \label{sec:supp_rgr_ablation}
\textbf{Reliability-aware Geometric Refinement.}
Table~\ref{tab:supp_rgr_ablation} compares full RGR with variants without feedback or token-wise reliability modulation. Full RGR achieves the lowest MMD ($0.1257\times10^{-4}$) and JSD (0.0272), while maintaining the lowest FID. Both ablated variants show degraded LiDAR fidelity, although the no-feedback variant achieves the lowest FVD. These results support the effectiveness of both RGR feedback and token-wise reliability modulation in improving LiDAR fidelity.

% ============================================================
% D. Additional Qualitative Results
% ============================================================

\section{Additional Qualitative Results}
\label{sec:supp_qualitative}

\begin{figure*}[p]
    \centering
    \includegraphics[width=\textwidth,height=0.45\textheight,keepaspectratio]
        {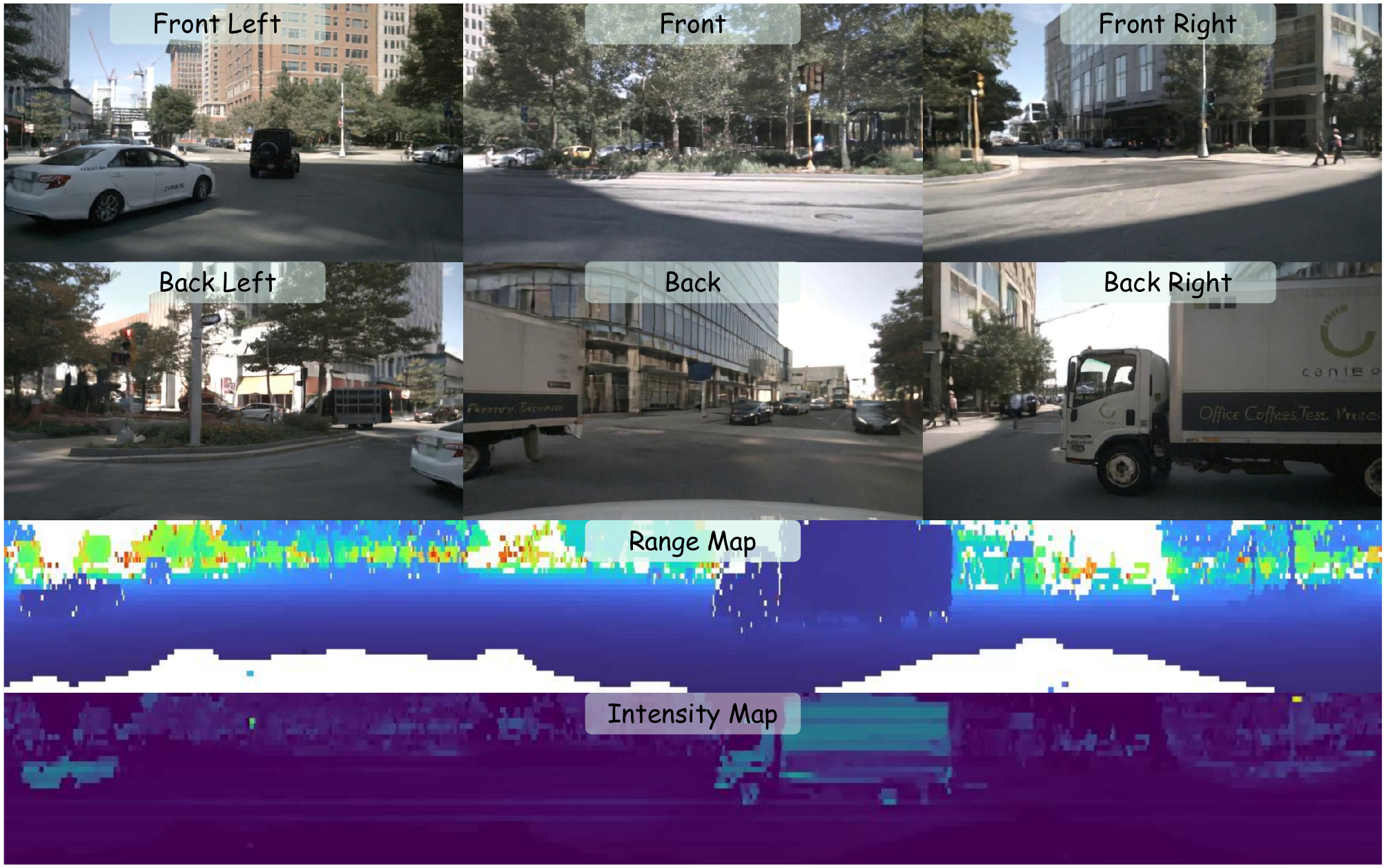}
    \caption{\textbf{Turning.} The ego vehicle turns at an urban intersection.}
    \label{fig:gmworld-turn}
\end{figure*}

\begin{figure*}[p]
    \centering
    \includegraphics[width=\textwidth,height=0.45\textheight,keepaspectratio]
        {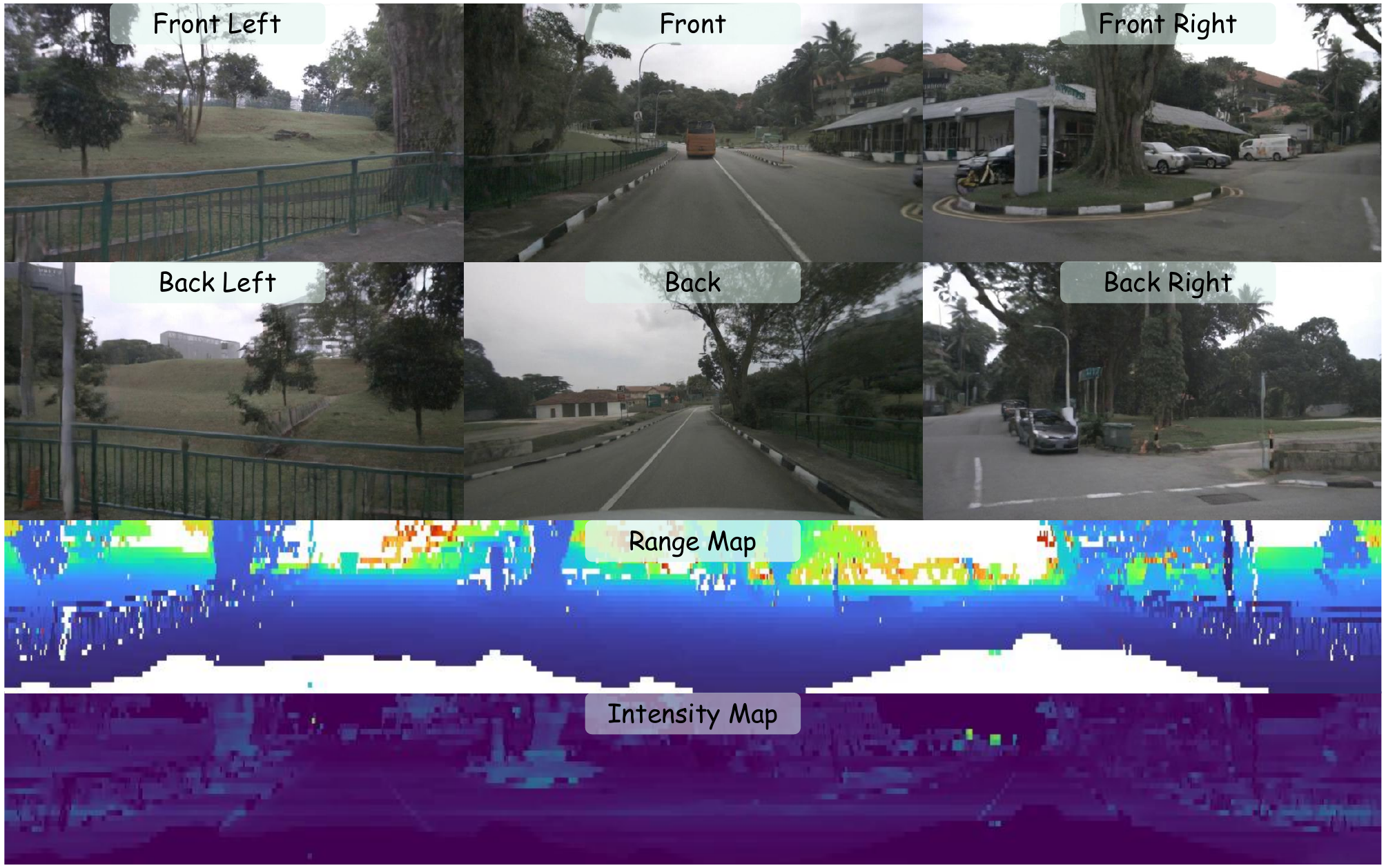}
    \caption{\textbf{Lane keeping.} The ego vehicle follows a bus along a tree-lined road.}
    \label{fig:gmworld-lane-keep}
\end{figure*}

\begin{figure*}[p]
    \centering
    \includegraphics[width=\textwidth,height=0.45\textheight,keepaspectratio]
        {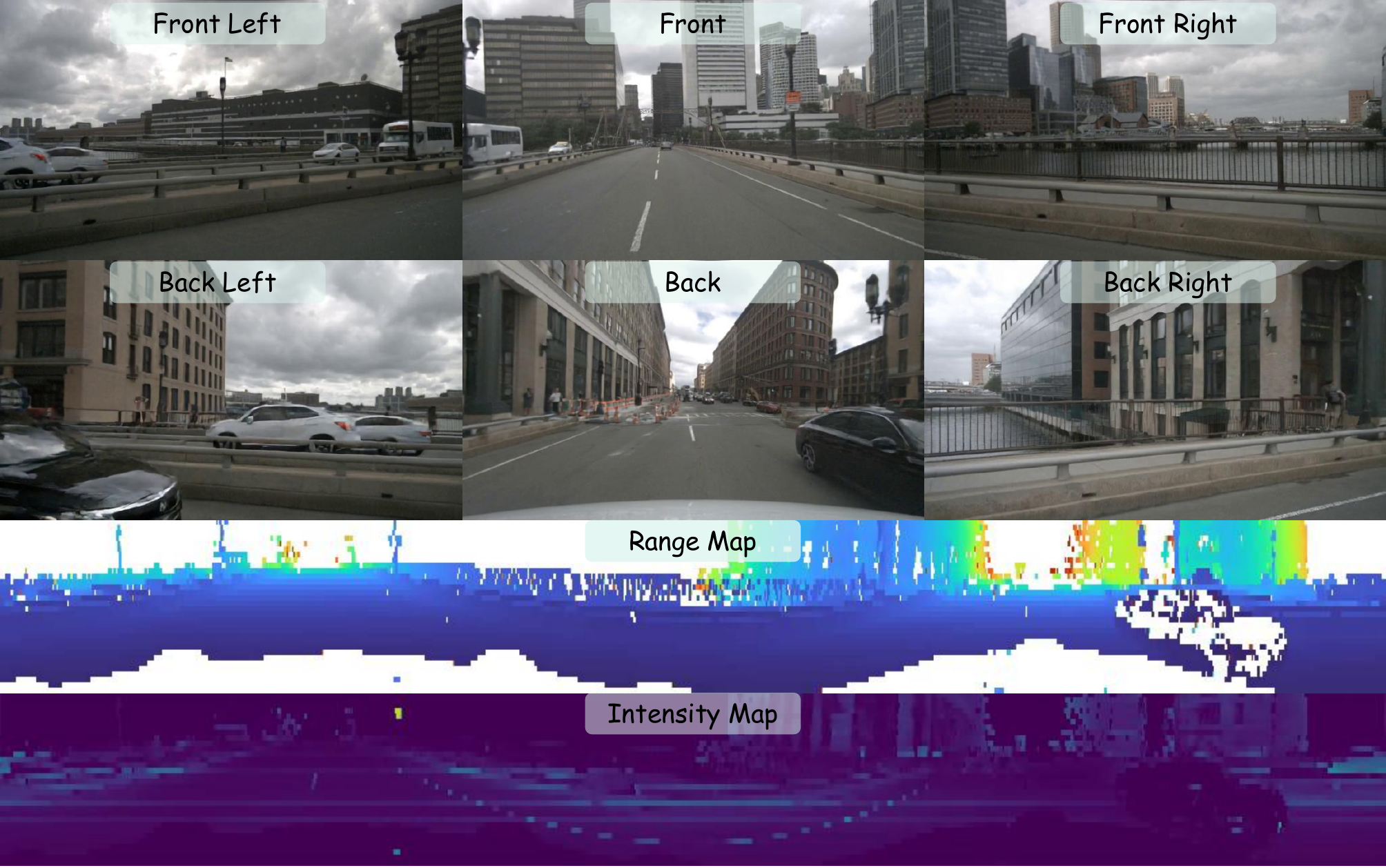}
    \caption{\textbf{Lane change.} The ego vehicle changes lanes on an urban bridge amid nearby traffic.}
    \label{fig:gmworld-lane-change-scene0101}
\end{figure*}

\begin{figure*}[p]
    \centering
    \includegraphics[width=\textwidth,height=0.45\textheight,keepaspectratio]
        {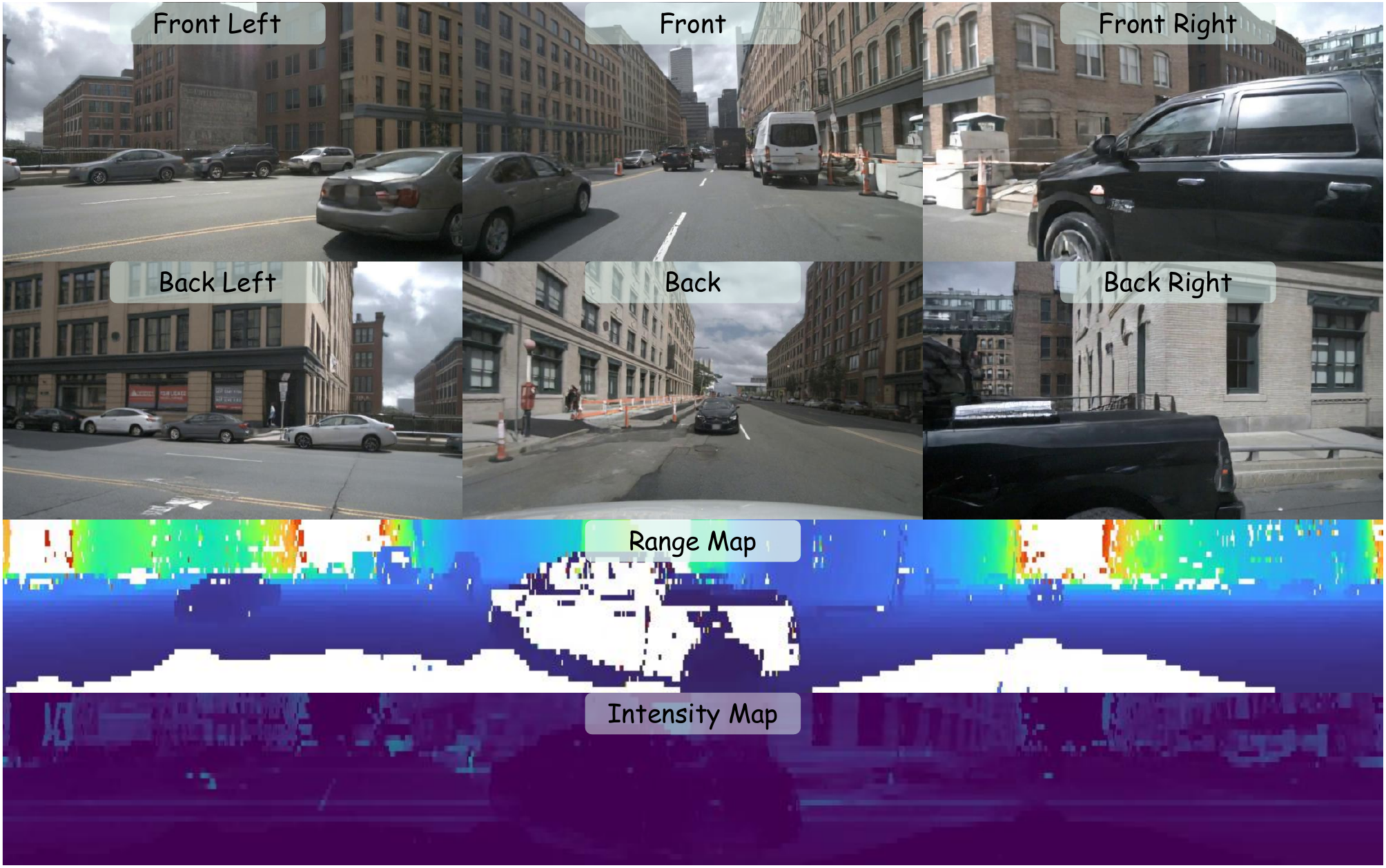}
    \caption{\textbf{Cut-in.} A nearby vehicle cuts into traffic on an urban street.}
    \label{fig:gmworld-cut-in}
\end{figure*}

\begin{figure*}[p]
    \centering
    \includegraphics[width=\textwidth,height=0.45\textheight,keepaspectratio]
        {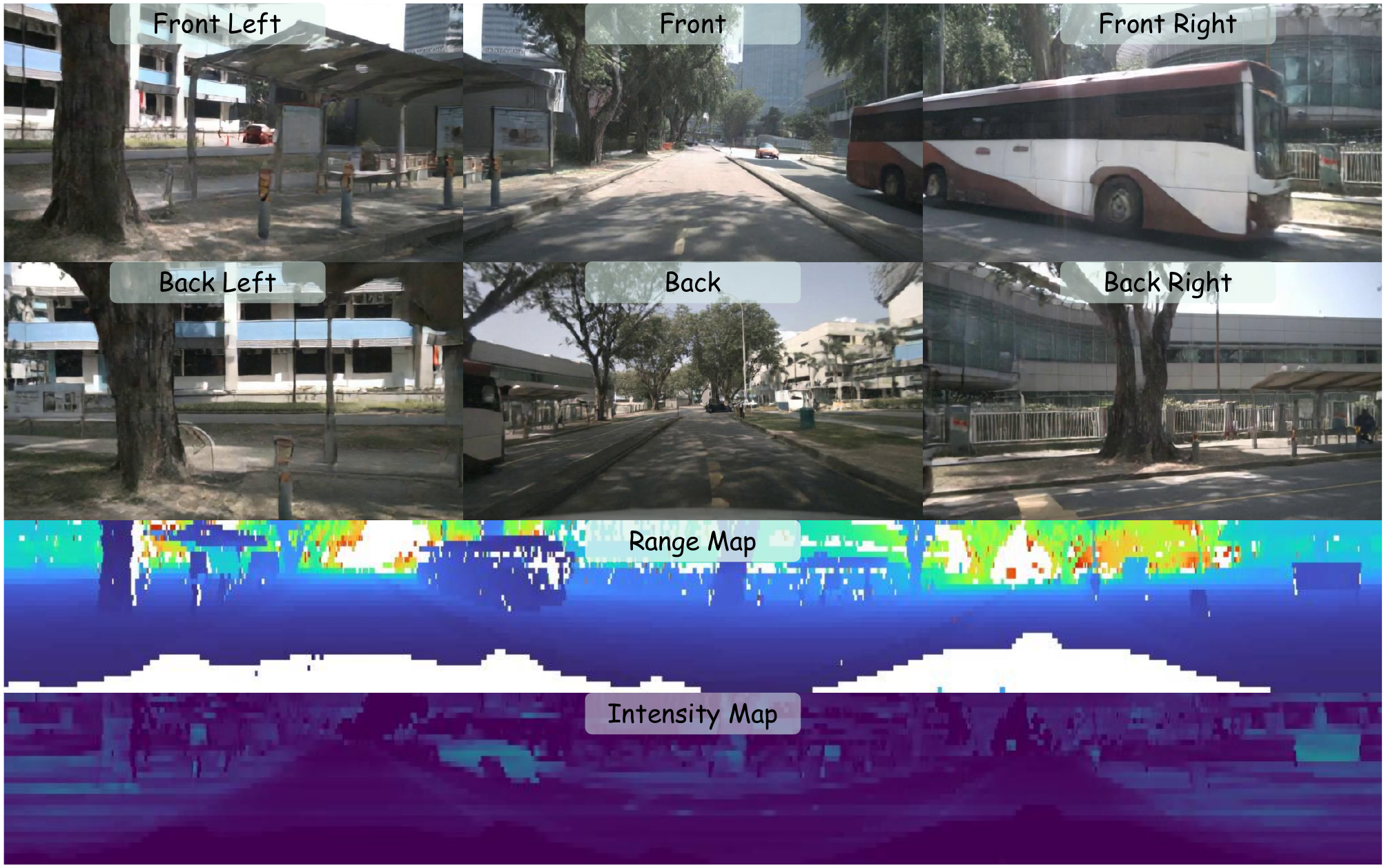}
    \caption{\textbf{Oncoming traffic.} An oncoming bus approaches and passes the ego vehicle.}
    \label{fig:gmworld-oncoming}
\end{figure*}

\begin{figure*}[p]
    \centering
    \includegraphics[width=\textwidth,height=0.45\textheight,keepaspectratio]
        {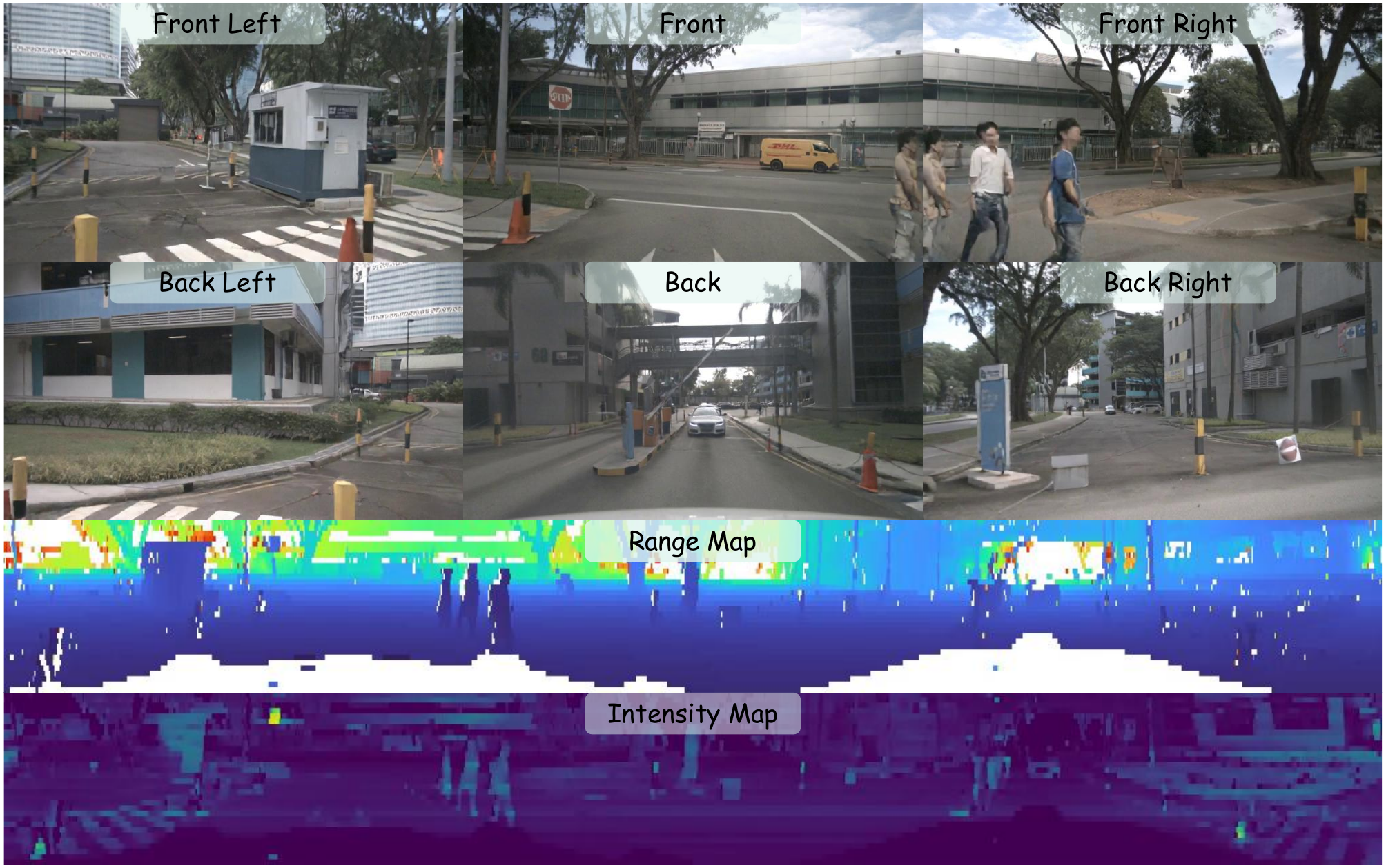}
    \caption{\textbf{Pedestrian crossing.} Pedestrians cross the road in front of the ego vehicle.}
    \label{fig:gmworld-vru}
\end{figure*}

\begin{figure*}[p]
    \centering
    \includegraphics[width=\textwidth,height=0.45\textheight,keepaspectratio]
        {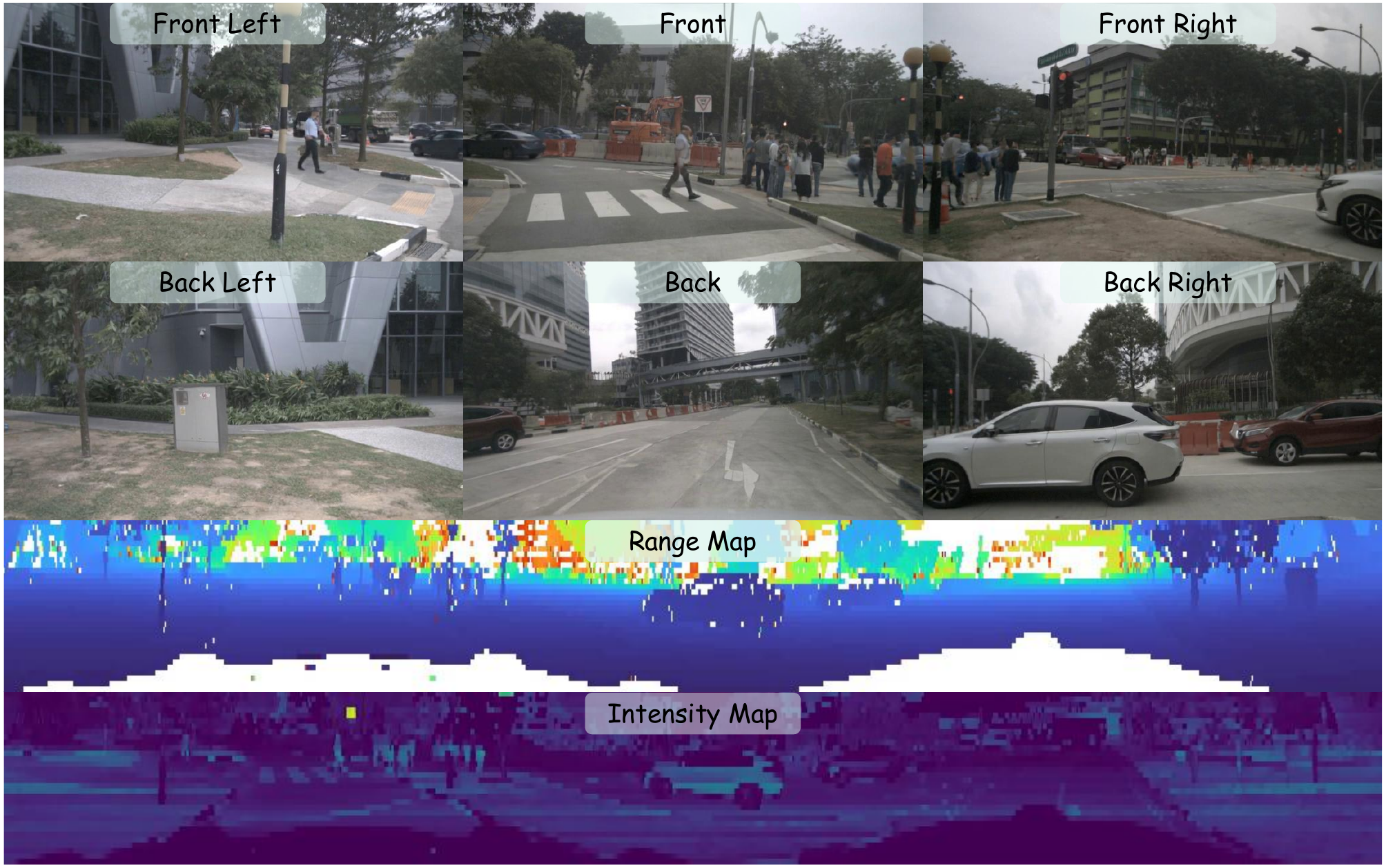}
    \caption{\textbf{Avoidance maneuver.} The ego vehicle maneuvers through an urban intersection with pedestrians and other vehicles nearby.}
    \label{fig:gmworld-avoidance}
\end{figure*}

% \subsection{Joint Camera and LiDAR Generation Across Driving Scenarios}
% \label{sec:supp_lidar_visualization}
\textbf{Joint Camera and LiDAR Generation Across Driving Scenarios.}
Figures~\ref{fig:gmworld-turn}--\ref{fig:gmworld-avoidance} show representative frames from clips generated by GMWorld across seven driving scenarios, each pairing six camera views with synchronized LiDAR range and intensity maps. To facilitate inspection of sparse LiDAR structures, we directly display the decoder's $128\times1024$ outputs before restoring the native scan grid. These examples qualitatively illustrate camera--LiDAR agreement in road structure and object placement across diverse driving scenarios and traffic conditions.

% Turning: scene-0561, clip0859

% Lane keeping: scene-0013, clip0035

% Lane change: scene-0101

% Cut-in: scene-0099, clip0250

% Oncoming traffic: scene-0035, clip0116

% Vulnerable road users: scene-0003, clip0012

% Avoidance

% Downstream 3D object detection
\begin{figure*}[p]
    \centering
    \includegraphics[width=\textwidth,height=0.45\textheight,keepaspectratio]
        {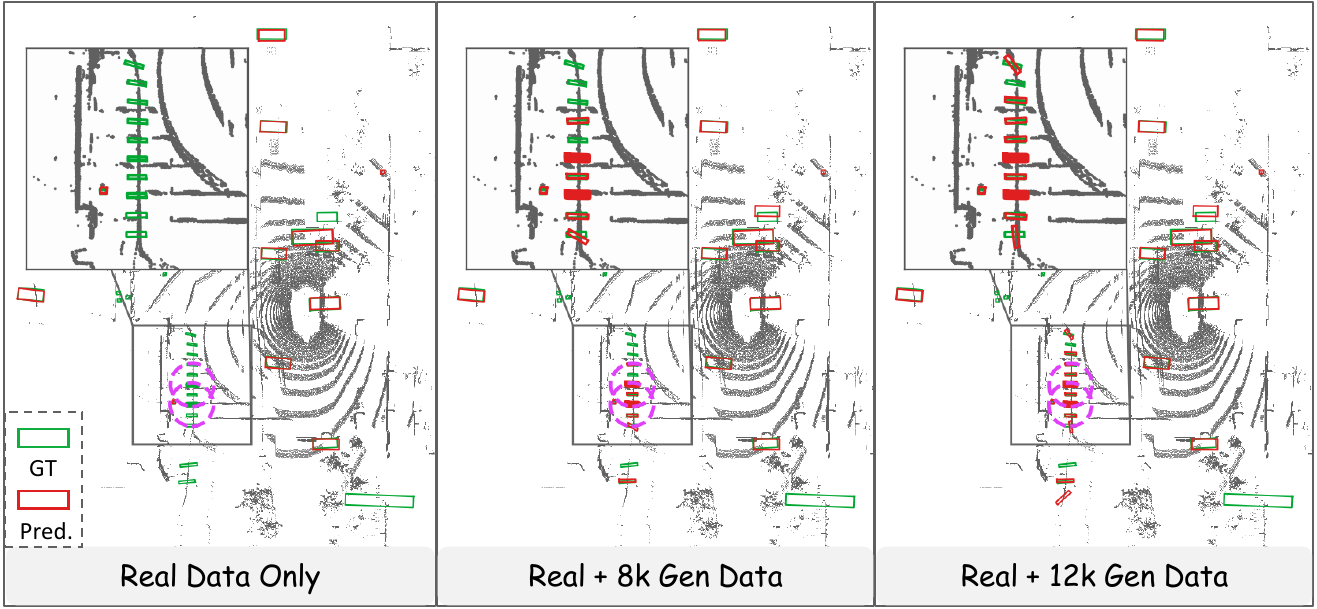}
    \caption{\textbf{Downstream 3D object detection.} From left to right, the panels show predictions for the same scene after training on real data alone and after adding 8k or 12k samples generated by GMWorld. Green boxes denote ground truth, and red boxes denote predictions. The insets show fewer missed detections among closely spaced objects as more generated samples are added.}
    \label{fig:supp_detection_visualization}
\end{figure*}

% \subsection{Downstream 3D Object Detection}
% \label{sec:supp_detection_visualization}
\textbf{Downstream 3D Object Detection.}
Figure~\ref{fig:supp_detection_visualization} compares bird's-eye-view predictions for the same scene after training on real data alone or with an additional 8k or 12k samples generated by GMWorld. In the enlarged region, the detector trained on real data alone misses most objects in a row of closely spaced ground-truth boxes. Adding 8k generated samples recovers several of these objects, while adding 12k yields detections that extend farther along the row. Augmentation with GMWorld samples may reduce missed detections among closely spaced objects.

\end{document}